%% file: Agreement_Center_Embedding_Gray.tex
\documentclass[11pt]{article}

\usepackage[preprint]{acl}

\usepackage{times}        
\usepackage{latexsym}     
\usepackage[T1]{fontenc}  
\usepackage[utf8]{inputenc} 
\usepackage{microtype}    
\usepackage{graphicx}     
\usepackage{booktabs}   
\usepackage{amsmath}    
\usepackage{inconsolata} 
\usepackage{multirow}
\usepackage{placeins}
\usepackage{needspace}
\usepackage{float}
\usepackage{cuted}
\usepackage{textcomp}
\title{When Agreement Breaks:\\
How LLMs Handle Competing Nouns in Center Embedding}

\author{David Miguel Gray \\
	The University of Memphis \\
	\texttt{dmgray2@memphis.edu}
} 

\begin{document}
\maketitle

\begin{abstract}
Does agreement at an embedded verb location depend on the number of a noun that precedes the noun it is supposed to match? And can we expect more grammatical accuracy as models scale? We created a benchmark (CE-Agree) consisting of sentences with double center embeddings (CE2) to test three potential agreement sites. We use a minimal pair completion task where verbs either agree or disagree in number with the controlling noun and compare critical-region likelihoods for eleven dense, open-weight autoregressive base models (124M--72B parameters). The eleven models are all least accurate at the middle verb (V\textsubscript{2}), whose controller is the second noun phrase, NP\textsubscript{2}. All eleven are more accurate when the first noun phrase matches the controller in number (averaging over the two cases where the noun nearest to V\textsubscript{2} (NP\textsubscript{3}) either agrees or disagrees in number with the controller). The 95\% bootstrap interval excludes zero for ten of the eleven models. In some cases, accuracy falls below chance when only the first noun mismatches: the controller and the nearest noun both favor the grammatical form. Larger models often do better when the nearest noun matches the controller, but greater size does not consistently improve accuracy when it mismatches. We also used a counterbalanced A/B forced-choice task, based on the minimal pair task, on seven proprietary systems from OpenAI and Anthropic. Six tests provided useful responses, and both sets of models continued to demonstrate less accurate agreement under conflict.
\end{abstract}


\section{Introduction}

A widely held assumption of recent language-model research is that scaling improves loss and, on the whole, improves benchmark performance \cite{brownLanguageModelsAre2020a,borgeaudTrainingComputeOptimalLarge2022,srivastavaImitationGameQuantifying2023a,nandaProgressMeasuresGrokking2023}. As our paper investigates this issue by using noun-verb number agreement, an example and accompanying terminology will prove useful.

\newcounter{lingexample}

\newcommand{\ex}[2][]{%
	\refstepcounter{lingexample}%
	\begin{list}{}{%
			\setlength{\leftmargin}{2em}%
			\setlength{\labelwidth}{1.5em}%
			\setlength{\labelsep}{0.5em}%
			\setlength{\itemsep}{0pt}%
			\setlength{\parsep}{0pt}%
			\setlength{\topsep}{2pt}%
		}%
		\item[{[\thelingexample]}] #1#2%
	\end{list}%
}
\emph{Agreement} requires the verb to match the \emph{number} (singular/plural) of the relevant noun phrase (NP). The NP that determines the verb's number is the \emph{controller}. In~[1], the controller is the plural noun phrase `the cups', so the verb must be the plural `are'.

\ex{The cups are heavy.}

\noindent In~[2], the controller is still `the cups' (NP\textsubscript{1}), even though the intervening singular noun `the cabinet' (NP\textsubscript{2}) is closer to the verb. The nearer noun should not determine agreement.

\ex{The cups in the cabinet are heavy.}

\noindent However, the intervening noun \textit{could} interfere with the agreement decision, resulting in the following error.

\ex[*]{The cups in the cabinet is heavy.}

\noindent Because of this possibility, when a noun that is not the controller could cause an agreement error, we call the non-controller noun an \emph{attractor}. Controller nouns and attractor nouns are considered \emph{incongruent}: they always disagree in number. When an attractor is successful in causing an agreement error, we say it \emph{interferes}.\footnote{We follow \citet{bockRegulatingMentalEnergy1992} in their use of `controller' and \citet{kandelNumberAttractionPronoun2024} in their use of `attractor', except we extend the application of attractor to a noun that disagrees with any controller, not just the subject.  Similarly, our use of congruence and incongruence is similar to \citet{lakretzExploringProcessingNested2020}, except our notion of congruence is global: all nouns have to agree in number. Incongruence is when any noun disagrees in number with the controller.}

Previous agreement results motivate asking whether larger models are more accurate when the controller and a nearby noun disagree in number
\citep{wilsonSubjectverbAgreementSeq2Seq2023a}. We use our CE-Agree benchmark to test that prediction within an English double-center-embedding (CE2) template.\footnote{CE-Agree can be found at \url{https://github.com/dmgray2/ce-agree}.}

Recent work in probing and interpretability has been cautiously optimistic that current models encode linguistic distinctions \citep{manningEmergentLinguisticStructure2020,jawaharWhatDoesBERT2019}. Such optimism isn't entirely misplaced, as evidence suggests LLMs learn rules: they learn a reusable procedure that can take different inputs and produce the correct outputs.  For example, networks trained on the same modular-addition task learned distinct algorithms to carry out the modular addition, which \citet{zhongClockPizzaTwo2023} call Clock and Pizza. What their circle isolation analysis reveals is that the models are computing functions. This goes beyond the more modest claim of saying what the models do can be described in functional terms.  Similarly, we can claim that verbal outputs of language models can be described as following syntactic rules. 

The more substantial question is whether scaling models allows language models to process linguistic tokens using syntactic rules. The reductionist alternative is that the outputs of language models satisfy syntactic constraints without representing or using syntax \citep{benderDangersStochasticParrots2021,dentellaTestingAILanguage2024,kendiukhovReviewDevelopmentalInterpretability2025}. Specific versions of this worry could appeal to a variety of short-string heuristic mechanisms.  Take the following tokenization of a singly center-embedded sentence (CE1) from the Qwen2.5 tokenizer:\footnote{The symbol \textvisiblespace{}
marks a space.}
\ex{\small [The][\textvisiblespace{}pilots][\textvisiblespace{}the][\textvisiblespace{}judge]\allowbreak
[\textvisiblespace{}praises][\textvisiblespace{}are][\textvisiblespace{}late][.]}

\noindent One example of a short-string heuristic could be a local token-association preference. Adjacent tokens such as [\textvisiblespace{}pilots] could prefer [\textvisiblespace{}praise] as opposed to [\textvisiblespace{}praises], given the commonality of the presentation of the grammatically correct tokens. 

Another local heuristic, call it \emph{distance-weighted token association}, could be  [\textvisiblespace{}pilots][*][*][*][\textvisiblespace{}are], where [*] are wildcard tokens which account for distance between tokens we would describe as a noun and verb. This heuristic could work as follows. The model has learned that [\textvisiblespace{}pilots] raises the score for [\textvisiblespace{}are]. This association could hold across several distances, and the influence of [\textvisiblespace{}pilots] on [\textvisiblespace{}are] would be stronger with fewer intervening tokens.  But let's say that the model also has a similar association in which [\textvisiblespace{}judge] raises the score for [\textvisiblespace{}is].  If [\textvisiblespace{}judge] were to replace the middle wildcard token, it could override the token [\textvisiblespace{}pilots]'s influence, and what we would describe as the grammatically incorrect copula [\textvisiblespace{}is] could be chosen. This is one of several possible accounts of how the attractor interference, often called the nearest noun effect, in sentence [3] could occur in an LLM.

Language models could also develop long-string heuristics given enough training and data.  This could allow models to learn patterns such as those in [4], which are common enough that a model could develop more complex long-string heuristics to account for multiple incongruent nouns.\footnote{Admittedly, what I am calling heuristic mechanisms are also rules. However, we can distinguish between computational rules such as distance weighting and rules requiring syntactic representations, such as a rule determining which noun controls a verb. The training of models presupposes that there are such computational rules, but not lexical rules.} 

What this means is that fluent linguistic outputs do not allow us to claim how they were produced. Nevertheless, behavioral tests can be used to test for the presence of hierarchical syntactic rules. The diagnostic conditions for those tests must make divergent predictions where the models' chosen verb numbers either conform to syntactic rules or short-string and long-string heuristics.

While discovering the presence of causally efficacious syntactic rules in LLMs might be a North Star for linguistic investigations into LLMs, we will use a more modest hypothesis as our stalking horse.

\begin{quote}
	\emph{Modest Hypothesis.}
	Human-theoretic syntactic distinctions (1) are increasingly reflected in
	behavior as models scale, (2) can be recovered from the models' internal
	states, and (3) help determine which linguistic outputs the models produce.
\end{quote}

\noindent We test a behavioral prediction of the first component: if greater scale strengthens controller-based agreement, V\textsubscript{2} accuracy should improve, even in incongruent contexts. Success at such a task would only serve as mild evidence for the presence of syntactic structures. Improvement under conflict would support this behavioral prediction. Persistent errors under conflict would limit what we can infer about controller-based agreement from improvements with scale.\footnote{I should note that we are only concerned with human-theoretic syntax: the syntactic rules that linguists posit, ignoring the obvious theoretical disagreements. What the Clock and Pizza example shows us is that there could be methods for producing outputs that appear to use human syntax, but use something quite different. That issue is beyond the scope of this article.}

CE2 sentences constitute our diagnostic template. For instance:

\ex{\small The pilot$_{\mathrm{N_1}}$ the mechanic$_{\mathrm{N_2}}$ the inspectors$_{\mathrm{N_3}}$ praise$_{\mathrm{V_3}}$ accuses$_{\mathrm{V_2}}$ is$_{\mathrm{COPULA}}$ late.}

\noindent The controller for `accuses'$_{\mathrm{V_2}}$ is `mechanic'$_{\mathrm{N_2}}$. Here `inspectors'$_{\mathrm{N_3}}$ is incongruent with the controller and is the attractor nearest V\textsubscript{2}, though it is not the only possible attractor: NP\textsubscript{1} can interfere as well \citep{franckSubjectverbAgreementErrors2002}.

To create configurations in which syntactic predictions diverge from long-string and short-string heuristic predictions, we use attractor interference in CE2 sentences. CE2 sentences are rare in speech and writing \citep{karlssonConstraintsMultipleCenterembedding2007}. In the CE2 sentences tested here, readers must keep track of three unfinished subject--verb dependencies and then resolve them from the innermost clause outward \citep{gibsonLinguisticComplexityLocality1998a}. Given the rarity of CE2 sentences in ordinary usage, we would expect models to have had relatively little direct exposure to these constructions during training. (However, a model could possibly generalize from CE1 sentences to sentences with more center embeddings.) Additionally, attractor interference is used to distinguish syntactic predictions from short-string heuristics. Consider the prefix again in [5], ``The pilot the mechanic the inspectors praise\ldots'' On a local token-association account in which the association between \emph{inspectors} and \emph{accuse} dominates other cues in the prefix, we would expect the model to favor \emph{accuse}. This is the prediction of a nearest-noun heuristic.\footnote{Taken literally, a nearest-noun heuristic presupposes linguistic representations, just not syntactic ones, as it identifies a noun and uses its grammatical number. The same preference could arise from learned associations between particular tokens without representing either category.} A model that follows the syntactic agreement relation would favor \emph{accuses}, since the controller of V\textsubscript{2} is the singular NP\textsubscript{2}, \emph{the mechanic}.

Now, when the nearest noun (NP\textsubscript{3}) agrees in number with the controller (NP\textsubscript{2}), both syntax and the mentioned heuristic accounts favor agreement between V\textsubscript{2} and its controller. Would it matter whether the first noun, NP\textsubscript{1}, also matches the controller? When GPT-2 analyzes sentence completions for agreement, it matters a great deal.

Previous work has shown that a noun preceding the controller can interfere with agreement in humans \cite{franckSubjectverbAgreementErrors2002} and modestly in transformer-based models \cite{lakretzExploringProcessingNested2020,lakretzCanRNNsLearn2021}. However, when testing models like GPT-2 with CE-Agree, we see a pronounced effect. GPT-2’s accuracy at the middle verb (V\textsubscript{2}) falls from 78.9\% to 26.1\% when the first of three congruent nouns changes number (see Table~\ref{tab:gpt2-v2-example}). In the latter incongruent condition, the controller, the nearest noun, and the majority of the three nouns all predict the grammatical form. Changing the number of the matrix subject (NP\textsubscript{1}) alone drove GPT-2 below chance at the middle verb, even though the nearest noun still agreed with that verb’s controller.

\begin{table}[H]
	\centering
	\small
	\setlength{\tabcolsep}{7pt}
	\renewcommand{\arraystretch}{1.1}
	\begin{tabular}{@{}lcc@{}}
		\toprule
		\textbf{NP\textsubscript{1}} &
		\shortstack{\textbf{NP\textsubscript{3}}\\\textbf{matches}} &
		\shortstack{\textbf{NP\textsubscript{3}}\\\textbf{mismatches}} \\
		\midrule
		Matches    & \shortstack{SSS, PPP\\78.9\%}
		& \shortstack{SSP, PPS\\77.4\%} \\[3pt]
		Mismatches & \shortstack{PSS, SPP\\26.1\%}
		& \shortstack{SPS, PSP\\23.4\%} \\
		\bottomrule
	\end{tabular}
	\caption{GPT-2 accuracy at V\textsubscript{2}. Each cell
		pools two number patterns. S and P denote singular and
		plural in NP\textsubscript{1}--NP\textsubscript{2}--NP\textsubscript{3}
		order. Match and mismatch are relative to the controller,
		NP\textsubscript{2}.}
	\label{tab:gpt2-v2-example}
\end{table}

For our study, we focus primarily on V\textsubscript{2} agreement in CE2 sentences. As there are three nouns per sentence, varying the number across these nouns gives us eight configurations (see Table 1). Consider the cases in which the nearest noun, NP\textsubscript{3}, agrees with the controller, NP\textsubscript{2}.
CE-Agree tests three agreement sites within the same sentence families. V\textsubscript{2} is the least accurate site in all eleven base models. We ask whether the NP\textsubscript{1} pattern persists across models, whether larger models are more accurate under conflict, and whether interference persists when proprietary systems (OpenAI and Anthropic models) choose between two continuations.
We extend the general finding of matrix-subject interference \citep{lakretzMechanismsHandlingNested2021} to English CE2 sentences. In GPT-2, a matrix-subject mismatch lowers V\textsubscript{2} accuracy by more than 50 percentage points in both nearest-noun conditions, even though grouping items by nearest-noun congruence alone yields near-chance accuracy in both groups.

\section{Related Work}

\subsection{Agreement attraction}

 Our work builds upon previous work on agreement attraction in psycholinguistics and computational linguistics. \citet[p.~523]{linzenAssessingAbilityLSTMs2016} introduced a number-prediction task in which a model must predict whether the upcoming verb is singular or plural for a prefix such as ``The keys to the cabinet \_\_\_\_''. Here, the subject is plural and the nearest noun is singular. The two nouns thus make different predictions about the verb, which is what makes agreement attraction informative in this case. \citet{marvinTargetedSyntacticEvaluation2018} extended this approach to other constructions, including relative clauses.

\citet{wilsonSubjectverbAgreementSeq2Seq2023a} report improvements on agreement tasks with larger sequence-to-sequence Transformers. With masked BERT, \citet{lasriDoesBERTReally2022} find lexical dependence that changes with the syntactic configuration. Our question is similar and asks whether accuracy under number conflict improves with scale in an autoregressive CE2 task.

\subsection{Center Embedding}

\citet{lakretzMechanismsHandlingNested2021} studied number agreement
in Italian nested clauses using long short-term memory (LSTM) recurrent neural network (RNN) and human participants.
Both made more errors at the embedded verb when the matrix and embedded subjects differed in number. Their long-nested construction
contained one center-embedded clause (CE1) and three noun phrases,
the third of which was the complement of a preposition.
\citet{lakretzCausalTransformersPerform2021} tested transformers on this
construction and reported results for all eight noun-number patterns.
On the English materials, the autoregressive transformers fell below
chance at the embedded verb on PSP items, where both other nouns
mismatch the singular controller. The masked models also fell below
chance on the reverse pattern (SPS). In human reading experiments, \citet{wagersAgreementAttractionComprehension2009} found that a noun preceding the embedded subject could reduce the disruption caused by a verb-number violation.

In contrast with \citet{lakretzCausalTransformersPerform2021}, our three nouns are in a CE2 construction, with the third noun
phrase also being the subject of an embedded clause, with its agreeing verb (V\textsubscript{3}) preceding V\textsubscript{2}. The structural difference is significant.  For Lakretz's study, when only the matrix subject
mismatches the embedded subject, GPT-2 scores about 83\% on PSS
and 97\% on SPP in the Long-Nested task
\citep[p.~3 of the supplement]{lakretzCausalTransformersPerform2021}.
With CE-Agree, it scores 27.6\% on PSS and 24.5\% on SPP, falling
below chance even though the controller and the nearest noun both
favor the grammatical form. Across all eleven base models,
V\textsubscript{2} accuracy is lower on average when the matrix
subject mismatches the controller, averaging over whether the
nearest noun matches it.

Using the long-nested task, \citet{lampinenCanLanguageModels2024a}
showed that a few examples could substantially improve performance
and also tested sentences with a further level of embedding.
In an artificial grammar with recursive number agreement,
\citet{lakretzCanRNNsLearn2021} found that several recurrent models
generalized better at the outermost and innermost dependencies than
at the intervening ones.

Other studies use center embedding to test who did what to whom. \citet{hardtSparksPureCompetence2025} found that, given examples, GPT-4 could answer such questions accurately even with several levels of embedding. \citet{madhusudanDogCatChased2026} paired sentences of the same structure that differed in semantic plausibility. As embedding deepened, the accuracy gap between plausible and implausible items widened. \citet{amouyalComparingHumanLanguage2026} compared humans and language models across seven constructions. On their version of CE2 items, the comprehension question targeted the innermost clause. In contrast, our CE-Agree benchmark measures a different aspect of performance: as each of the three verbs is reached, which number form does the model prefer?

Lexical content can also affect agreement itself. \citet[p.~1196]{gulordavaColorlessGreenRecurrent2018} tested agreement
in sentences that are nonsensical but grammatical. They illustrate the idea with ``The colorless green ideas I ate with the chair sleep furiously.'' The intent was to reduce the usefulness of familiar word combinations for agreement, and they found their home-trained RNN could achieve agreement over longer distances. \citet{lasriSubjectVerbAgreement2022a} found that both humans and BERT made more agreement errors in nonsensical sentences, especially when an attractor was present.

\subsection{Linear Proximity and Agreement Attraction}

A nearest-noun account holds that verbs agree with the closest preceding noun. \citet{zacharopoulosAssessingInfluenceAttractorverb2023} test whether attraction gets stronger as you move the nearest noun closer to the matrix verb, while keeping sentence length fixed (e.g., Proximal Attractor: ``The writer who knows the happy
young \underline{journalists} \underline{climbs}'' in the proximal condition and ``The writer who knows the \underline{journalists} the most \underline{climbs}'').\footnote{Underlined terms are attractors and targeted verbs.} Both language models they tested (GPT-Neo 1.3B and T5) were sensitive to that distance, with T5 being sensitive to the presence of an attractor. In human production, \citet{franckSubjectverbAgreementErrors2002} found that the structurally higher noun could induce more agreement errors than the linearly closer noun. In their materials, both potential attractors followed the subject head, as in ``The helicopter for the flights over the canyon'' vs. ``The helicopter for the flight over the canyons''.

CE-Agree tests hierarchy and distance using a different method. By varying which noun mismatches the controller, CE-Agree compares attraction from nouns that differ in both linear distance from the target verb and syntactic position (e.g., SSP vs. PSS with the middle noun as the controller). We can also vary the number of attractors (e.g., SSP vs. PSP). Admittedly, these sentences are hardly fit for human consumption. We chose double center embedding in part because its rarity makes memorization of familiar long strings a less plausible explanation for success.

\section{Experimental Design}

\subsection{The Structure of CE2}

The sentences for this benchmark are CE2 sentences that follow the same template, where \(N_i\) is the head noun of \(\mathrm{NP}_i\):\\

	\emph{The N\textsubscript{1} [the N\textsubscript{2}  [the N\textsubscript{3}
	V\textsubscript{3}]  V\textsubscript{2}] COPULA late}.\\

\noindent NP\textsubscript{1} is the \emph{matrix subject} and controls agreement on the main predicate with the copular verb (`is'/`are'). The first embedding, marked by the outermost brackets, is an object relative clause that is both \emph{finite} (has a verb with tense and subject agreement) and \emph{zero-marked} (there is no overt complementizer like `that' to mark the relative clause). (We use zero-marked clauses to eliminate a possible model cue as to the relative clause boundaries.) The second embedded clause has the same structure as the first. The embeddings have a recursive structure in which each relative clause is placed between the head noun of the subject and the verb of the clause that contains it.  NP\textsubscript{1} controls COPULA agreement, NP\textsubscript{2} controls V\textsubscript{2} agreement, and NP\textsubscript{3} controls V\textsubscript{3} agreement.

We call each of the agreement sites (V\textsubscript{3}, V\textsubscript{2}, and COPULA) a \emph{checkpoint}.

We use a closed lexicon of 20 nouns for occupations and other human roles and 15 transitive verbs across all conditions.\footnote{All nouns have distinct singular and plural forms. Appendix~\ref{app:dataset-details} gives the lexical selection criteria.} We draw V\textsubscript{3} and V\textsubscript{2} from the transitive verbs. The final copula always takes the same predicate adjective, `late', so a change of adjective cannot explain differences in COPULA accuracy.

\subsection{Number Patterns and Sentence Families}

An NP-number pattern is an ordered triplet giving the number of NP\textsubscript{1}, NP\textsubscript{2}, and NP\textsubscript{3}. For example, an SSP family exhibits the following number pattern:
\begin{quote}
	\small
	\raggedright
	V\textsubscript{3}: The student the detective the authors \textbf{protect}/\textbf{protects} blames is late.\\
	V\textsubscript{2}: The student the detective the authors protect \textbf{blames}/\textbf{blame} is late.\\
	COPULA: The student the detective the authors protect blames \textbf{is}/\textbf{are} late.
\end{quote}
\noindent Each item is a \emph{minimal pair}. Its two continuations differ only in the number of the verb at the checkpoint. A \emph{sentence family} contains three minimal-pair items. All three use the same \emph{lexical frame} (the nouns sampled for NP\textsubscript{1}, NP\textsubscript{2}, and NP\textsubscript{3} and the verbs sampled for V\textsubscript{3} and V\textsubscript{2}) and the same NP-number pattern. The \emph{template} is the structural arrangement those words occupy. What changes within a family is the checkpoint at which we test agreement.\footnote{This grouping gives us a partial lexical control. We can compare accuracy across checkpoints within the same choice of nouns, verbs, and template.}

The 2,000 sentence families are roughly balanced across the eight NP-number patterns. Since each family tests three checkpoints, CE-Agree contains 6,000 items before model scoring.

\subsection{Attractor Regimes and Number Patterns}
The eight NP-number patterns fall into four \emph{regimes}. (Appendix~\ref{app:np-pattern-results} reports the results for each pattern separately.) The two coordinates compare NP\textsubscript{3} with NP\textsubscript{1} and NP\textsubscript{2}, respectively (0 for a match, 1 for a mismatch).

\begin{table}[H]
	\centering
	\small
	\setlength{\tabcolsep}{6pt}
	\begin{tabular}{@{}lccc@{}}
		\toprule
		\textbf{Regime} & \textbf{NP\textsubscript{3}:NP\textsubscript{1}} & \textbf{NP\textsubscript{3}:NP\textsubscript{2}} & \textbf{Patterns} \\
		\midrule
		$(0,0)$ & match & match & SSS, PPP \\
		$(0,1)$ & match & mismatch & SPS, PSP \\
		$(1,0)$ & mismatch & match & PSS, SPP \\
		$(1,1)$ & mismatch & mismatch & SSP, PPS \\
		\bottomrule
	\end{tabular}
	\caption{Regimes and their corresponding noun-number patterns.}
	\label{tab:attractor_regimes}
\end{table}

\subsection{The {V\textsubscript{2}} Checkpoint as Primary Diagnostic}

At V\textsubscript{2}, agreement with the controller (NP\textsubscript{2}) and agreement with the nearest noun (NP\textsubscript{3}) predict different verb forms whenever those nouns differ in number. This is why we focus on V\textsubscript{2}. The matrix subject (NP\textsubscript{1}) provides us with a second attractor location for testing alternative heuristics that could account for interference. The other checkpoints give us two comparisons within the same family: NP\textsubscript{3} controls V\textsubscript{3}, and NP\textsubscript{1} controls the copula across both embeddings.

\subsection{Diagonal Contrast and Nearest-Noun Mismatch Drop at V\textsubscript{2}}

To estimate the difference associated with NP\textsubscript{1} across both nearest-noun conditions, we use the \emph{NP\textsubscript{1} diagonal contrast} shown in the \(2 \times 2\) table.
\[
\begin{array}{c|cc}
	& \text{NP}_3=\text{NP}_2 & \text{NP}_3\neq\text{NP}_2 \\
	\hline
	\text{NP}_3=\text{NP}_1 & (0,0) & (0,1) \\
	\text{NP}_3\neq\text{NP}_1 & (1,0) & (1,1)
\end{array}
\]
{\small
	\[
	\Delta_{\mathrm{diag}}
	=
	\frac{\operatorname{acc}(0,0) + \operatorname{acc}(1,1)}{2}
	-
	\frac{\operatorname{acc}(0,1) + \operatorname{acc}(1,0)}{2}.
	\]
}
\noindent Here \(\operatorname{acc}(i,j)\) is V\textsubscript{2} critical-region accuracy in regime \((i,j)\). In \((0,0)\), NP\textsubscript{3} matches both other nouns. In \((1,1)\), it mismatches both. Since there are only two number values, NP\textsubscript{1} and NP\textsubscript{2} must agree with each other in either case. Off the diagonal, in \((0,1)\) and \((1,0)\), NP\textsubscript{3} matches exactly one of them, signaling that NP\textsubscript{1} and NP\textsubscript{2} must disagree.

A positive diagonal contrast therefore means that V\textsubscript{2} accuracy is higher on average when NP\textsubscript{1} matches the V\textsubscript{2} controller, NP\textsubscript{2}. The two nearest-noun conditions receive equal weight on each side of the comparison. See Table~\ref{tab:v2_regime_contrasts} for the diagonal contrast for the V\textsubscript{2} checkpoint.

The \emph{nearest-noun mismatch drop} (NNMD) is the difference in V\textsubscript{2} accuracy between items in which the nearest noun, NP\textsubscript{3}, matches the controller, NP\textsubscript{2}, and items in which it mismatches. We pool items from regimes \((0,0)\) and \((1,0)\) for the match condition and from \((0,1)\) and \((1,1)\) for the mismatch condition.

This gives every item in its condition equal weight, whereas the NP\textsubscript{1} diagonal contrast gives each regime equal weight.\footnote{Recomputing the nearest-noun drop with equal weight for the two NP\textsubscript{1} conditions changes the estimate by less than 0.14 percentage points in every model.}

We calculate the drop in Table~\ref{tab:v2_results} as\\
{\small
    \setlength{\abovedisplayskip}{3pt}
    \setlength{\belowdisplayskip}{3pt}
    \setlength{\abovedisplayshortskip}{2pt}
    \setlength{\belowdisplayshortskip}{2pt}
	\[
	\mathrm{NNMD}
	=
	\operatorname{Acc}_{\mathrm{V2}}(N_3=N_2)
	-
	\operatorname{Acc}_{\mathrm{V2}}(N_3\neq N_2).
	\]
}
\noindent Here \(N_3=N_2\) means that NP\textsubscript{3} matches the V\textsubscript{2} controller NP\textsubscript{2} in number, and \(N_3\neq N_2\) means that it mismatches the controller.

\input{v4_tables/table_v2_regime_contrasts}
\input{v4_tables/table_v2_main_results}

\subsection{Scoring and Statistical Inference}

To test an agreement checkpoint, we provide each model with two minimal-pair sentences, allowing the model to tokenize the two sentences. This makes sure each verb checkpoint is tokenized \emph{in context}, which might include the space before a word as part of the token. We also tokenize each sentence up to where the continuations of the minimal pair diverge (i.e., the \emph{prefix}) to determine where to begin scoring. The models use the two provided sentence continuations to make next-token predictions. The scorer uses the model's next-token probabilities for the region of the continuation where the tokens differ (up to where the next token is the same). The scorer sums the conditional log probabilities of the different token strings in the two continuations, known as the \emph{critical region} \citep{newmanRefiningTargetedSyntactic2021}. If the grammatically correct critical region receives the higher score, it is treated as correct. This focuses the comparison on the disagreement points of the minimal pairs and reduces the contribution of later words to scoring. Appendix~\ref{app:tokenization-robustness} checks the NNMD on shared single-token spans. The separate counterbalanced forced-choice A/B task is in Appendix~\ref{app:forced-choice-outline}.

We counted exact ties in the critical-region scores as incorrect. Across all three checkpoints, this accounted for 7.9\% of items in GPT-2 and 1.0--1.6\% in the other models. Assigning half credit for ties or excluding them changed the nearest-noun mismatch drop by less than .007 and the NP\textsubscript{1} diagonal contrast by less than .025.

For both the diagonal contrast and NNMD, we report central 95\% intervals from a non-parametric bootstrap with 10,000 resamples. We resample V\textsubscript{2} items to estimate sampling variability. In Appendix~\ref{app:np-pattern-results}, we use exact binomial tests to compare accuracy within each number pattern with chance (0.5). 

At a reviewer's suggestion, we extended our model evaluations to include proprietary models (see Section 4). Since comparable token probabilities weren't accessible for the critical region tests we performed on open-weight models, we used a different task with the same CE-Agree dataset. We used a counterbalanced forced-choice task. More precisely, we tested the 2,000 V\textsubscript{2} items twice, with the A/B answer positions reversed. For the seven proprietary models (six included in the accuracy results), we scored the returned answers. We averaged correctness over the two A/B answer positions. As our eleven open-weight \textit{base} models are not instruction-tuned to consistently return just an A/B answer, we scored the more probable answer label for the A/B task (Appendix~\ref{app:forced-choice-outline}).

\section{Models and Compute}
\label{sec:models}

Our study evaluated open-weight and proprietary models. We tested eleven dense, open-weight, decoder-only autoregressive base models: GPT-2 124M \citep{Radford2019LanguageMA}, Pythia-410M \citep{bidermanPythiaSuiteAnalyzing2023}, Llama-3.2-1B, Llama-3.2-3B, Llama-3.1-70B \citep{grattafioriLlama3Herd2024}, and Qwen2.5 models at 1.5B, 3B, 7B, 14B, 32B, and 72B parameters \citep{qwenQwen25TechnicalReport2025a}. We used \textit{base} non-instruction-tuned models.

The counterbalanced forced-choice V\textsubscript{2} task included the same eleven open-weight models and seven proprietary models. We tested proprietary models from OpenAI (GPT-3.5 Turbo, GPT-4.1, GPT-5, GPT-5.6 Sol) and Anthropic (Claude Opus 4.1, Claude Opus 4.5, Claude Opus 5). See Table~\ref{tab:models} in Appendix~\ref{app:model-information} for open-weight models' IDs, model cards, and revision numbers. See Table~\ref{tab:proprietary-models} for proprietary models' recorded API identifiers, documentation, and response interface.

Compute for this project was made available through an NSF ACCESS allocation \cite{boernerACCESSAdvancingInnovation2023}.\footnote{The open-weight model scoring runs were on an ARM-based HPC utilizing NVIDIA GH200 Grace-Hopper nodes. Each node provides four H100 GPUs. Each GPU is paired with a Grace CPU. Larger model runs used a four-GPU node with automatic device placement. Stimulus generation, score aggregation, statistical analysis, and table construction were performed on a standard x86-64 workstation. We report these hardware details for reproducibility of the model-scoring and statistical inference steps. The scoring scripts, software environment, and representative job templates are located in the repository.} For open-weight model testing, weights were loaded in bfloat16. 

\section{Results}

\subsection{Overall Accuracy Across Checkpoints}

\begin{figure}[!t]
	\centering
	\includegraphics[width=\columnwidth]{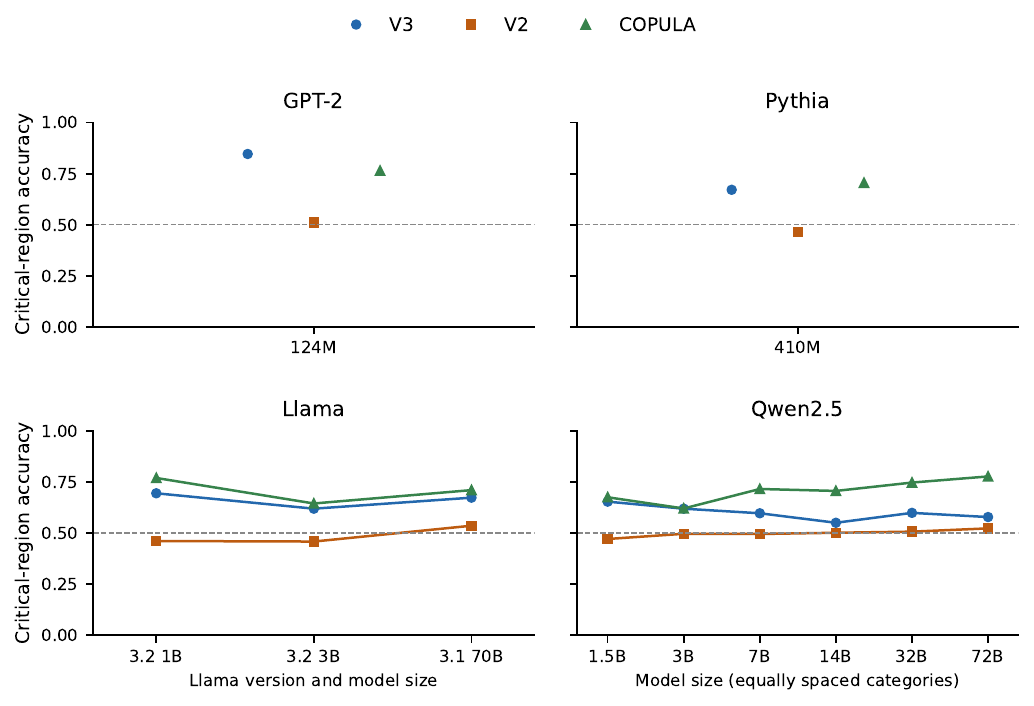}
	\caption{Critical-region accuracy at the V\textsubscript{3}, V\textsubscript{2}, and COPULA checkpoints averaged across all 2,000 items (congruent and incongruent) per checkpoint. Each panel shows one model family. The Llama panel includes versions 3.2 and 3.1.}
	\label{fig:checkpoint_accuracy}
\end{figure}

V\textsubscript{2} accuracy is the lowest of the three checkpoints in every model (Figure~\ref{fig:checkpoint_accuracy}). Averaged across models, critical-region accuracy is .646 at V\textsubscript{3}, .494 at V\textsubscript{2}, and .713 at COPULA. For Qwen2.5-72B the corresponding values are .579, .523, and .778. For Llama-3.1-70B they are .674, .536, and .711.

\subsection{V\textsubscript{2} Agreement and the First Noun Phrase}

Table~\ref{tab:v2_regime_contrasts} reports V\textsubscript{2} accuracy in the four regimes. The diagonal contrast estimates the accuracy difference associated with NP\textsubscript{1} matching the controller while giving equal weight to the two NP\textsubscript{3} number conditions.

The contrast is positive in all eleven base models. Its 95\% bootstrap interval excludes zero in ten. Pythia-410M is the exception (.010, 95\% CI [$-.034$, .053]), with accuracy close to chance in each regime. GPT-2 has the largest contrast (.534, 95\% CI [.497, .571]). GPT-2 is highly resistant to the nearest noun mismatching the controller, still scoring .774. When just NP\textsubscript{1} mismatches the controller, the score drops to .261, and it does only slightly worse when NP\textsubscript{1} and NP\textsubscript{3} disagree in number with the controller (.234). Thus, the NP\textsubscript{1} difference seen in the Introduction persists when the nearest noun favors the other verb form. We also see a broad but very uneven upward trajectory in accuracy at scale with globally congruent sentences.

The relative sizes of the two mismatch costs vary across models. With Qwen2.5-72B, accuracy is .869 when all three nouns agree, .626 when only NP\textsubscript{1} mismatches the controller, .486 when only NP\textsubscript{3} mismatches, and .117 when both mismatch. Appendix~\ref{app:np-pattern-results} separates singular and plural controllers within each regime. In most cases, except for when both nouns disagree with the controller, agreement accuracy is better for plural agreement conditions.

\subsection{V\textsubscript{2} Attractor Interference}

Table~\ref{tab:v2_results} groups the same V\textsubscript{2} items by whether the nearest noun, NP\textsubscript{3}, matches the controller, NP\textsubscript{2}. A larger positive drop means that the model loses more accuracy when these nouns disagree.

The NP\textsubscript{3}-mismatch drops for GPT-2 (.022), Pythia-410M (-.003), and Llama-3.2-1B (.016) all have 95\% confidence intervals that include zero. The intervals for the remaining models lie above zero. For example, Qwen2.5-1.5B scores .548 when NP\textsubscript{3} matches the controller and .394 when it mismatches.

The two largest base models have the biggest V\textsubscript{2} mismatch drops in our sample. Llama-3.1-70B scores .690 when NP\textsubscript{3} matches the controller and .382 under conflict. Qwen2.5-72B scores .747 and .299, respectively. The larger models, greater than 7B, tend to have higher matches and larger drops. This doesn't present an extremely clear scaling pattern, but it is interesting to note increasing drops at scale. However, a low drop can be misleading.\footnote{The very small nearest-noun drop and almost-at-chance match and mismatch scores obscure the more interesting findings in the diagonal contrast, as the high-scoring NP\textsubscript{1} match regimes (0,0) and (1,1) are each pooled with a low-scoring NP\textsubscript{1} mismatch regime (0,1) and (1,0).}
Table~\ref{tab:v2_results} shows the two accuracies alongside each gap.

\subsection{Forced-Choice Results}

We \href{https://doi.org/10.17605/OSF.IO/P3A7M}{preregistered the forced-choice extension} after the critical-region scoring results were analyzed. For our eleven open-weight models, the critical-region scoring and counterbalanced forced-choice scoring agreed on the direction of the global congruence gap in nine cases\footnote{The global congruence gap is the difference between global congruence accuracy and accuracy when either or both non-controller nouns mismatch the NP\textsubscript{2} controller.}. There was also modest agreement in the ranking of gap sizes (Spearman's $\rho=.336$). As predicted, GPT-5.6 Sol and Claude Opus 5 both exceeded the base-model mean when all nouns agreed, and both lost accuracy when either or both non-controllers mismatched. Both used a forced A/B response in place of the registered free-text response. Table~\ref{tab:forced-choice-endpoints-outline} gives us both the estimates and intervals.

\section{Discussion}

The scaling results challenge the behavioral prediction of the Modest Hypothesis. The hypothesis makes the behavioral prediction that large models should improve where controller agreement and nearest-noun agreement predict different verbs. We do not see consistent improvement in those cases. However, within the Qwen2.5 family, the 72B model outperformed the 1.5B model when the nearest noun matched the controller and scored lower when it mismatched. Other large models also showed significant drops in performance with agreement interference. However, the current study with CE2 structures uncovered linguistic behaviors that the two heuristics (nearest noun and the three-noun majority heuristic that predicts the majority noun will determine agreement) failed to explain. Whether these are best explained by heuristics or linguistic rules (even bad ones) is an open question.

In future work, we could use distributed alignment search (DAS)
\citep{geigerFindingAlignments2024} to test whether models use an internal
representation of number and how that influences agreement. In particular, we could look at how NP\textsubscript{1}'s number influences V\textsubscript{2}. We would search for a component of the activations
at NP\textsubscript{1} whose replacement with the corresponding component
from a sentence with the opposite NP\textsubscript{1} number shifts the
model's preference at V\textsubscript{2} toward that number. We would
then repeat the swap using the same component on CE2 items not used in the search for number.
For each swap, the target sentence would stay fixed, and the source
sentence would match it in NP\textsubscript{2} and NP\textsubscript{3}
number. The assumption is that the singular and plural forms of a noun have a predictable role in the computation of verb agreement.  If swapping the relevant number component in both number directions shifts the model's preference at V\textsubscript{2} in the predicted directions, this evinces that the component functions as a representation of NP\textsubscript{1}'s number in this type of agreement computation.

\section{Conclusion}

I take the following to be the highlights of this study. First, when testing LLMs with CE-Agree, the middle verb (V\textsubscript{2}) was the least accurate of the three agreement sites in all eleven base models (see Figure \ref{fig:checkpoint_accuracy}).

Second was the profound attractor interference at NP\textsubscript{1}. Even when the nearest noun agreed with the controller, GPT-2's accuracy fell from 78.9\% to 26.1\% when only the matrix subject (NP\textsubscript{1}) mismatched the controller. We calculated the NP\textsubscript{1} match/mismatch advantage separately for items where the nearest noun matched or mismatched the controller. Then, we averaged the two estimates with equal weight (i.e., the diagonal contrast). The average was positive in all eleven base models, and the 95\% bootstrap interval was completely above zero in ten base models (see Table \ref{tab:v2_regime_contrasts}).

Third, in the critical region scoring task, accuracy in cases of nearest-noun attractor interference did not improve with model size. As measured by NNMD (see Table \ref{tab:v2_results}), the two largest models, Llama-3.1-70B and Qwen2.5-72B, showed the largest drop (.308 and .448, respectively). How these models represent and use syntactic information remains an open question.

Fourth, in the counter-balanced forced-choice task, all open-weight base models with at least 1B parameters, and all GPT and Claude models with valid A/B responses scored lower when one or both non-controller nouns mismatched the controller (see Table  \ref{tab:forced-choice-all-models-outline}). The two most current proprietary models tested, GPT‑5.6 Sol and Claude Opus 5, lost approximately 25.9 points and 34.5 points, respectively.

Collectively, the attractor interference results and the scaling results put pressure on the behavioral prediction of the Modest Hypothesis.
\section*{Limitations}

CE-Agree tests number agreement in one English double center-embedding template, using a closed lexicon and relative clauses without overt markers. The fixed template lets us compare number configurations within the same construction. While this template allows us to control several potential confounds, it also comes with some limitations. The template ties the matrix subject to the first noun position (NP\textsubscript{1}), so either its linear position or location in the syntactic noun hierarchy could explain its effect on V\textsubscript{2}. Additionally, NP\textsubscript{3} and the immediately preceding verb, V\textsubscript{3}, carry the same number. Thus, the nearest-noun mismatch drop could reflect interference from either word or both\footnote{Interestingly, if both NP\textsubscript{3} and V\textsubscript{3} contributed to attractor interference, the mismatch drop might be larger in this template than similar templates where V\textsubscript{3} doesn't overtly mark a number, as with regular past-tense verbs.}. Additionally, the rarity of CE-2 in ordinary usage gives only indirect evidence of how often the models encountered such constructions during training. As such, the protection CE-2 provides against long-string heuristics may be limited. A similar concern is present regarding short-string heuristics. Our lexicons of occupation nouns and semantically appropriate verbs describing human activities would allow models to draw on familiar word combinations or the plausibility of particular noun-verb pairings. A test with grammatical but semantically anomalous sentences could help assess this possibility \citep{gulordavaColorlessGreenRecurrent2018}. 

Regarding our scaling claim, our results describe how agreement varies with \emph{parameter} count among the eleven dense, decoder-only base models tested. But comparisons among existing models can also reflect differences in training data and procedures.

Finally, \textit{extending} our tests to include proprietary models involved implementing different testing procedures. The counterbalanced forced-choice task introduced testing differences that could influence the results. While we scored our open-weight models on A/B label probabilities, we scored our proprietary models on returned answers. These methods are not identical and could have introduced additional differences in our forced-choice results.  

Both critical-region and counterbalanced forced-choice tasks measure which verb form a model favors. While I take it that we have provided evidence against the Modest Hypothesis' interpretation of LLMs' behavior, whether the model represents the syntactic distinctions at issue and uses them in the production of verbal behavior is still an open question \citep{luEncodedNotDecoded2026}.

\paragraph{Reproducibility}
\url{https://github.com/dmgray2/agreement-interference}
includes stimuli, archived scores, analysis and scoring code, and
environment records for reproducing the reported tables and figures.
Code is MIT-licensed. \url{https://github.com/dmgray2/ce-agree} is the dedicated benchmark repository. Benchmark materials are CC BY 4.0.

\section*{Acknowledgments}

 This work used Delta CPU and Delta AI at the National Center for Supercomputing Applications (NCSA) through allocation CIS251295 from the Advanced Cyberinfrastructure Coordination Ecosystem: Services and Support (ACCESS) program, which is supported by U.S. National Science Foundation grants 2138259, 2138286, 2138307, 2137603, and 2138296. Thanks to the Centre for Philosophy and AI Research (PAIR) at Friedrich-Alexander-Universität, and to Vincent C. Müller and Sascha Benjamin Fink, in particular, for a Senior Visiting Fellowship during which I began to develop these ideas. Also, thanks to Grusha Prasad for discussion and advice at an early stage of this project.  


{\sloppy
\bibliography{references,custom}
\par}


\clearpage
\appendix
\raggedbottom
\twocolumn[{%
\begin{minipage}{\textwidth}
	
\section*{Appendix}
\vspace{-0.7\baselineskip}

\section{Model Information}
\label{app:model-information}

\begin{table}[H]
	\centering
	\footnotesize
	\setlength{\tabcolsep}{4pt}
	\begin{tabular}{llll}
		\toprule
		\textbf{Family} & \textbf{Size} &
		\textbf{Hugging Face model ID (linked to model card)} &
		\textbf{Revision} \\
		\midrule
		GPT-2 & 124M &
		\href{https://huggingface.co/openai-community/gpt2}{\texttt{openai-community/gpt2}} &
		\href{https://huggingface.co/openai-community/gpt2/tree/607a30d783dfa663caf39e06633721c8d4cfcd7e}{\texttt{607a30d783df}} \\
		Pythia & 410M &
		\href{https://huggingface.co/EleutherAI/pythia-410m}{\texttt{EleutherAI/pythia-410m}} &
		\href{https://huggingface.co/EleutherAI/pythia-410m/tree/9879c9b5f8bea9051dcb0e68dff21493d67e9d4f}{\texttt{9879c9b5f8be}} \\
		Llama 3.2 & 1B &
		\href{https://huggingface.co/meta-llama/Llama-3.2-1B}{\texttt{meta-llama/Llama-3.2-1B}} &
		\href{https://huggingface.co/meta-llama/Llama-3.2-1B/tree/4e20de362430cd3b72f300e6b0f18e50e7166e08}{\texttt{4e20de362430}} \\
		Llama 3.2 & 3B &
		\href{https://huggingface.co/meta-llama/Llama-3.2-3B}{\texttt{meta-llama/Llama-3.2-3B}} &
		\href{https://huggingface.co/meta-llama/Llama-3.2-3B/tree/13afe5124825b4f3751f836b40dafda64c1ed062}{\texttt{13afe5124825}} \\
		Llama 3.1 & 70B &
		\href{https://huggingface.co/meta-llama/Llama-3.1-70B}{\texttt{meta-llama/Llama-3.1-70B}} &
		\href{https://huggingface.co/meta-llama/Llama-3.1-70B/tree/349b2ddb53ce8f2849a6c168a81980ab25258dac}{\texttt{349b2ddb53ce}} \\
		Qwen2.5 & 1.5B &
		\href{https://huggingface.co/Qwen/Qwen2.5-1.5B}{\texttt{Qwen/Qwen2.5-1.5B}} &
		\href{https://huggingface.co/Qwen/Qwen2.5-1.5B/tree/8faed761d45a263340a0528343f099c05c9a4323}{\texttt{8faed761d45a}} \\
		Qwen2.5 & 3B &
		\href{https://huggingface.co/Qwen/Qwen2.5-3B}{\texttt{Qwen/Qwen2.5-3B}} &
		\href{https://huggingface.co/Qwen/Qwen2.5-3B/tree/3aab1f1954e9cc14eb9509a215f9e5ca08227a9b}{\texttt{3aab1f1954e9}} \\
		Qwen2.5 & 7B &
		\href{https://huggingface.co/Qwen/Qwen2.5-7B}{\texttt{Qwen/Qwen2.5-7B}} &
		\href{https://huggingface.co/Qwen/Qwen2.5-7B/tree/d149729398750b98c0af14eb82c78cfe92750796}{\texttt{d14972939875}} \\
		Qwen2.5 & 14B &
		\href{https://huggingface.co/Qwen/Qwen2.5-14B}{\texttt{Qwen/Qwen2.5-14B}} &
		\href{https://huggingface.co/Qwen/Qwen2.5-14B/tree/97e1e76335b7017d8f67c08a19d103c0504298c9}{\texttt{97e1e76335b7}} \\
		Qwen2.5 & 32B &
		\href{https://huggingface.co/Qwen/Qwen2.5-32B}{\texttt{Qwen/Qwen2.5-32B}} &
		\href{https://huggingface.co/Qwen/Qwen2.5-32B/tree/1818d35814b8319459f4bd55ed1ac8709630f003}{\texttt{1818d35814b8}} \\
		Qwen2.5 & 72B &
		\href{https://huggingface.co/Qwen/Qwen2.5-72B}{\texttt{Qwen/Qwen2.5-72B}} &
		\href{https://huggingface.co/Qwen/Qwen2.5-72B/tree/efba10c8e54e91e0d9570ab5f7b51a958474d4cb}{\texttt{efba10c8e54e}} \\
		\bottomrule
	\end{tabular}
	\caption{Open-weight base models used for the critical-region likelihood and forced-choice tasks. The abbreviated revision numbers of each model revision link to the full commit hash.}
	\label{tab:models}
\end{table}

\begin{table}[H]
	\centering
	\footnotesize
	\setlength{\tabcolsep}{4pt}
	\begin{tabular}{llll}
		\toprule
		\textbf{Model} & \textbf{Recorded API identifier} &
		\textbf{Documentation} & \textbf{Response interface} \\
		\midrule
		GPT-3.5 Turbo & \texttt{gpt-3.5-turbo-0125} &
		\href{https://developers.openai.com/api/docs/models/gpt-3.5-turbo}{API model page} &
		Free text$^{\dagger}$ \\
		GPT-4.1 & \texttt{gpt-4.1-2025-04-14} &
		\href{https://developers.openai.com/api/docs/models/gpt-4.1}{API model page} &
		Forced A/B tool call \\
		GPT-5 & \texttt{gpt-5-2025-08-07} &
		\href{https://openai.com/index/gpt-5-system-card/}{System card} &
		Forced A/B tool call \\
		GPT-5.6 Sol & \texttt{gpt-5.6-sol} &
		\href{https://deploymentsafety.openai.com/gpt-5-6}{System card} &
		Forced A/B tool call \\
		Claude Opus 4.1 & \texttt{claude-opus-4-1-20250805} &
		\href{https://assets.claude.com/9fa30625273bafdf5af82c93719d7ca606485a16.pdf}{System card addendum} &
		Forced A/B tool call \\
		Claude Opus 4.5 & \texttt{claude-opus-4-5-20251101} &
		\href{https://assets.claude.com/bf10f64990cfda0ba858290be7b8cc6317685f47.pdf}{System card} &
		Forced A/B tool call \\
		Claude Opus 5 & \texttt{claude-opus-5} &
		\href{https://anthropic.com/claude-opus-5-system-card}{System card} &
		Forced A/B tool call \\
		\bottomrule
	\end{tabular}
	\caption{The proprietary models used in the counterbalanced forced-choice task. The GPT-5.6 Sol and Claude Opus 5 identifiers are the API aliases recorded for the runs. $^{\dagger}$GPT-3.5 Turbo returned all
		4,000 responses. Zero passed strict A/B validation, so the run
		is reported as a format failure in accordance with our preregistered procedures.}
	\label{tab:proprietary-models}
\end{table}
\end{minipage}
}]

\section{Dataset Details}
\label{app:dataset-details}

We created a stimulus generator that uses two fixed lexicon files. The noun lexicon contains 20 occupation nouns. Occupation nouns have the advantage of being count nouns and can plausibly serve as subjects in the embedded clauses. Additionally, each noun has a distinct singular and plural form.

The verb lexicon contains 15 transitive verbs. The verbs we chose for this lexicon can take human subjects and objects and have distinct third-person singular present and plural forms, as in `accuses'/`accuse'. We avoided auxiliary verbs, modal verbs, verbs requiring prepositional complements, and multi-word predicates for our lexicon.

The generator samples nouns for all three noun phrase positions and verbs for the V\textsubscript{3} and V\textsubscript{2} positions. At the final copula, the generator supplies `is' or `are', followed by `late'.

The dataset, CE-Agree, contains 2,000 CE2 sentence families. Each sentence in a family tests number agreement at the three checkpoints, V\textsubscript{3}, V\textsubscript{2}, and COPULA. This creates a total of 6,000 CE2 minimal-pair items.

The eight NP-number patterns are roughly balanced:

\begin{center}
	\scriptsize
	\setlength{\tabcolsep}{5.5pt}
	\renewcommand{\arraystretch}{1.05}
	\begin{tabular}{lcccccccc}
		\toprule
		\textbf{Pattern} & SSS & SSP & SPS & SPP & PSS & PSP & PPS & PPP \\
		\midrule
		\textbf{Families} & 243 & 260 & 248 & 249 & 257 & 257 & 232 & 254 \\
		\bottomrule
	\end{tabular}
\end{center}

\noindent Seeded random sampling produced slightly different family counts across patterns. The captions of the pattern tables give the counts for each cell.

\section{COPULA Analysis}
\label{app:copula-analysis}

\begin{figure}[H]
	\centering
	\includegraphics[width=\columnwidth]{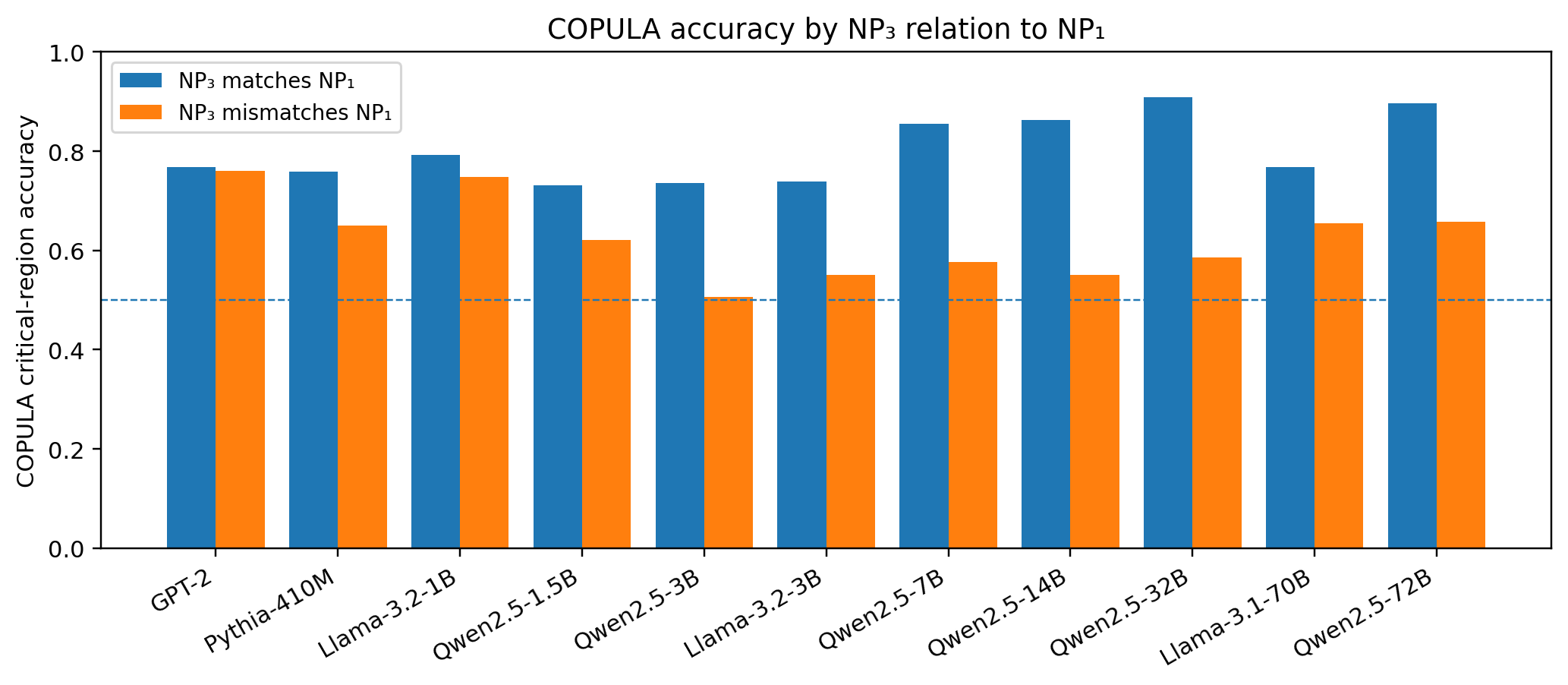}
	\caption{COPULA critical-region accuracy in cases where NP\textsubscript{3} matches the controller NP\textsubscript{1} (blue) or mismatches it (orange). The dashed line marks chance.}
	\label{fig:copula_attractor}
\end{figure}

\begin{figure}[H]
	\centering
	\includegraphics[width=\columnwidth]{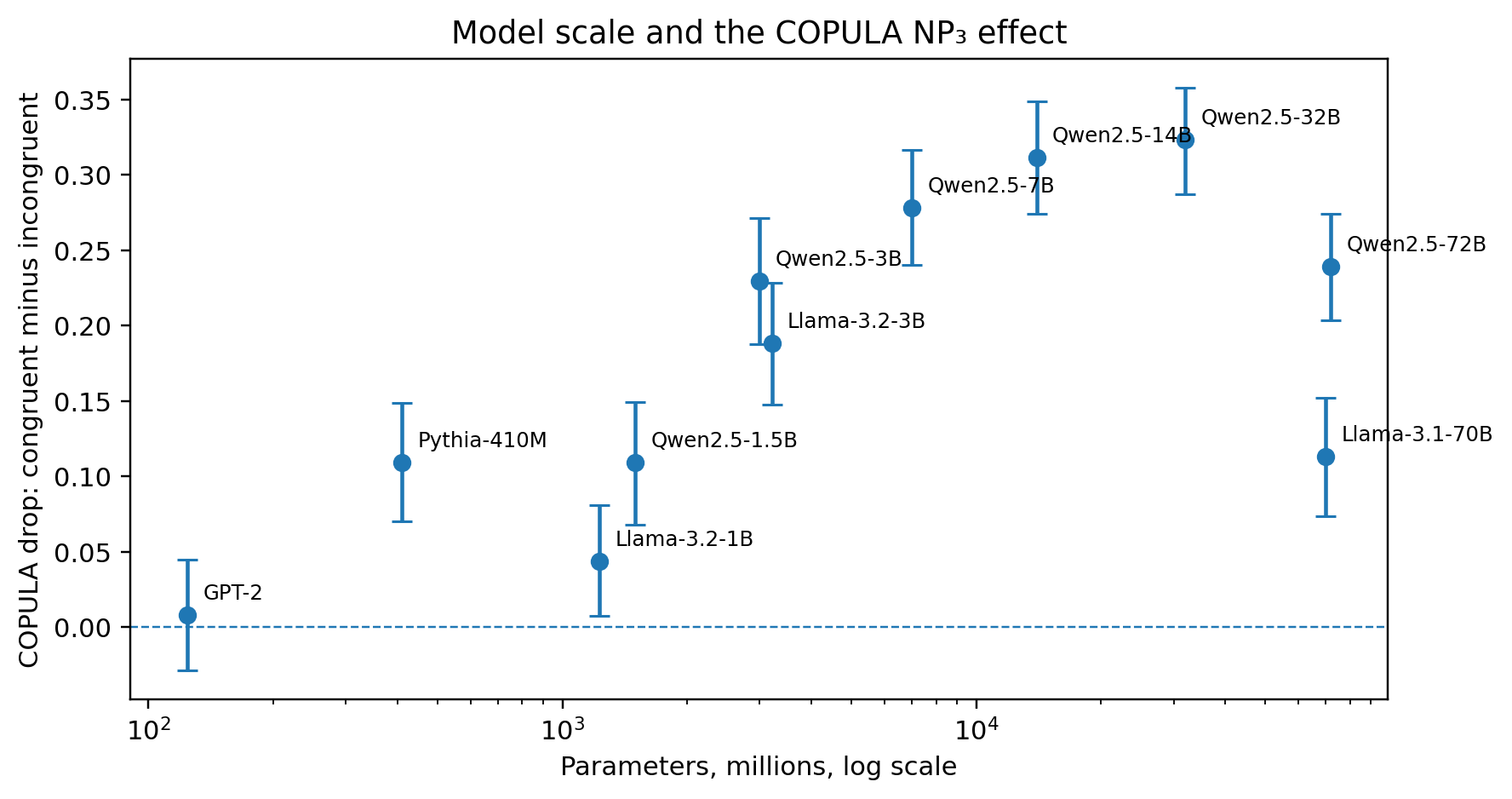}
	\caption{COPULA accuracy in cases where NP\textsubscript{3} matches the controller minus accuracy when it mismatches, by parameter count (log scale). The error bars give 95\% bootstrap confidence intervals.}
	\label{fig:scaling_copula}
\end{figure}

NP\textsubscript{1} controls agreement at the final copula. Figure~\ref{fig:copula_attractor} compares accuracy when NP\textsubscript{3} matches NP\textsubscript{1} and when it mismatches. Figure~\ref{fig:scaling_copula} plots the difference against model size.

For GPT-2, the COPULA accuracy drop is .008. In Qwen2.5, it rises from .278 for the 7B model to .311 for the 14B model to .323 for the 32B model, then falls to .239 for the 72B model. Llama-3.1-70B has a smaller drop (.113). These results demonstrate how models can do relatively well at the matrix verb while having difficulty with agreement inside the embedded clause.

\FloatBarrier

\section{NP-Number Pattern Results}
\label{app:np-pattern-results}

Each regime combines two number patterns while retaining their congruency/incongruency patterns regarding noun position. The following tables show which differences between the two number patterns the regime average can conceal.

For each model, the V\textsubscript{2} and COPULA tables report a two-sided exact binomial test against chance accuracy (0.5) within each number pattern.

\paragraph{V\textsubscript{2} Pattern Results.}

\input{v4_tables/table_pattern_v2_stacked.tex}

The clearest V\textsubscript{2} pattern is an asymmetry between singular and plural controllers in the regimes where only 1 noun mismatches. When NP\textsubscript{3} is the only noun that mismatches the V\textsubscript{2} controller, large models do much better in PPS than in SSP. For Qwen2.5-72B, PPS accuracy is .690, while SSP accuracy is .304. For Llama-3.1-70B, PPS is .720, while SSP is .346. The same asymmetry appears when NP\textsubscript{1} is the only mismatching noun: Qwen2.5-72B scores .807 on SPP but .451 on PSS, and Llama-3.1-70B scores .795 on SPP but .467 on PSS.

Whether the mismatching noun is NP\textsubscript{1} or NP\textsubscript{3}, the choice of the singular form is often more vulnerable to interference than the choice of the plural form. This resembles human agreement errors where a plural attractor more readily disrupts singular agreement than the reverse \citep{bockBrokenAgreement1991}. This similarity does not imply the source of the errors is the same.

When both non-controllers mismatch NP\textsubscript{2}, several large models fall below chance in at least one number pattern. Qwen2.5-72B scores .101 on SPS and .132 on PSP. For this model, the different patterns in this regime make little difference.

\FloatBarrier
\paragraph{COPULA Pattern Results.}

\input{v4_tables/table_pattern_copula_stacked.tex}

At COPULA, NP\textsubscript{1} is the controller. For the two-coordinate regimes, a first coordinate of 1 identifies the cases where NP\textsubscript{3} mismatches the controller. If NP\textsubscript{3} was the sole determinant of agreement, the \((1,1)\) and \((1,0)\) columns would both show lower accuracy than the \((0,0)\) and \((0,1)\) columns. However, that ordering does not hold across models.

In several Qwen models, the lowest COPULA accuracies occur in regime \((1,0)\) (SPP and PSS). What distinguishes these cases is that both embedded nouns, NP\textsubscript{2} and NP\textsubscript{3}, agree with each other and disagree with the matrix subject, NP\textsubscript{1}. The number relation between the nearest noun and the subject alone cannot distinguish these cases from ones in which only that noun disagrees with the subject.

\section{Tokenization Robustness}
\label{app:tokenization-robustness}

In a \textit{post hoc} check, we reanalyzed the saved V\textsubscript{2} scores to see whether the nearest-noun accuracy gap persisted when the grammatical and ungrammatical continuations differed in exactly one token in the recorded critical span. For the ten models other than Pythia-410M, 1,636 of the 2,000 families met this criterion for every model. The 364 excluded families had `admire/admires', `consult/consults', or `criticize/criticizes' at V\textsubscript{2}. Including Pythia reduced the common set to 1,094 families and also excluded `accuse/accuses', `blame/blames', `interrupt/interrupts', and `praise/praises' at V\textsubscript{2}.

\begin{figure*}[!t]
    \centering
    \includegraphics[width=0.72\textwidth]{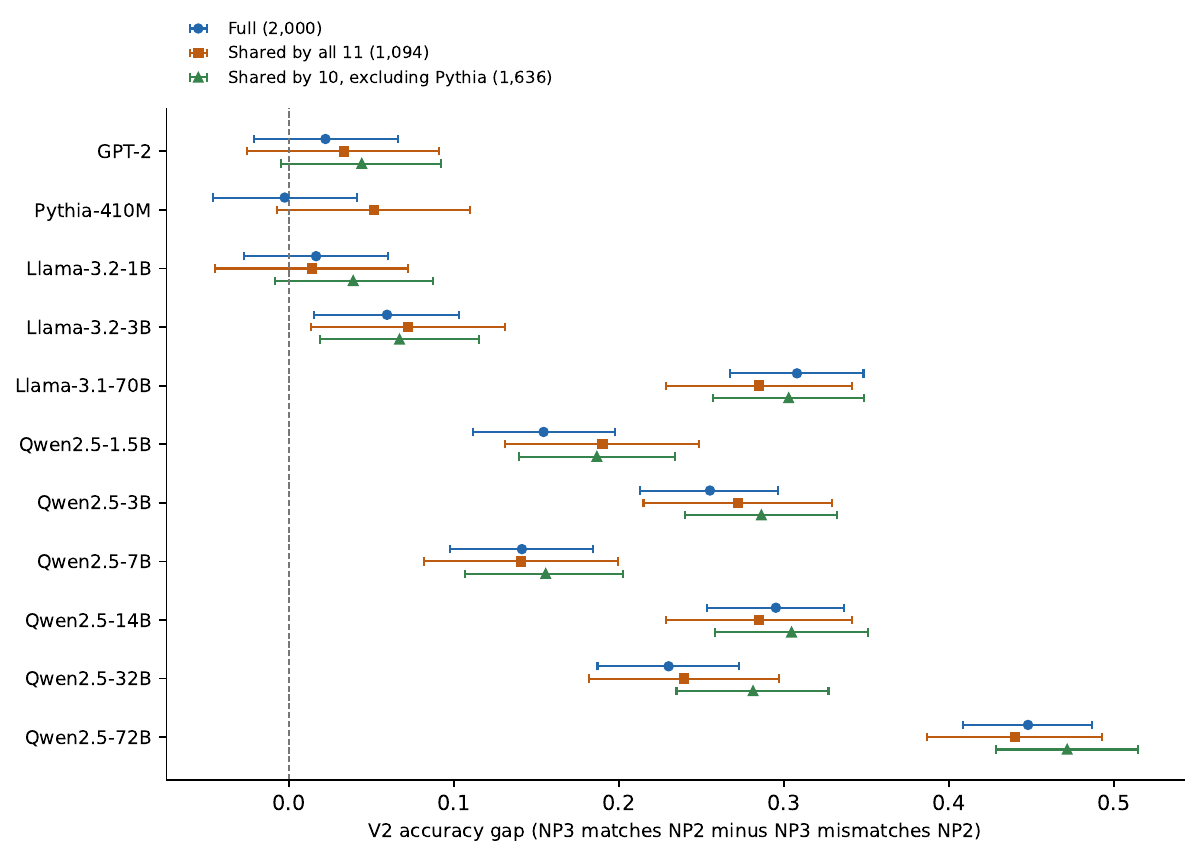}
    \caption{\textit{Post hoc} tokenization check for the V\textsubscript{2} nearest-noun accuracy gap. Each point shows accuracy with NP\textsubscript{3} matching the controller (NP\textsubscript{2}) minus accuracy with it mismatching. The plot compares the gap in accuracy for all 2,000 families with the gap in accuracy re-estimated with just the one-token critical spans: the 1,094 families shared by all 11 models and the 1,636 shared by the 10 models other than Pythia-410M. Error bars give 95\% bootstrap intervals from 20,000 family resamples.}
    \label{fig:tokenization-robustness}
\end{figure*}

Figure~\ref{fig:tokenization-robustness} and Table~\ref{tab:tokenization-robustness} show the comparison of the complete dataset with the two single-token subsets. The 95\% bootstrap intervals widened slightly on the smaller subsets. Nevertheless, the same eight models had intervals above zero for the complete dataset and the two subsets. The eight models met the Holm-adjusted $0.05$ threshold in all three analyses.

\input{v4_tables/table_tokenization_robustness.tex}

\section{Forced-Choice Task}
\label{app:forced-choice-outline}

For the counterbalanced forced-choice task, each model was presented with the minimal pair of verb continuations for the prefix, each continuation labeled `A' or `B'. Then the model was presented with the same sentence but with the choices `A' and `B' swapped. A score of 1 was given if the model chose the grammatical continuation in both orders, .5 if only one was correct, and 0 if neither was correct. A model that always chooses the same answer position thus averaged .5. In 497 items, both non-controller nouns match NP\textsubscript{2}. In the remaining 1,503, one or both mismatch. The difference in accuracy between these groups is the global congruence gap.

Table~\ref{tab:forced-choice-endpoints-outline} shows how much GPT-5.6 Sol and Claude Opus 5 scored above the base-model mean when all nouns matched. It also shows how much accuracy they each lost under number conflict. We computed 95\% percentile intervals from 10,000 item resamples within the eight number patterns.

Table~\ref{tab:forced-choice-all-models-outline} gives the results for all models and how often each model chose correctly in both orders. For each open-weight base model, A and B were single tokens in context. We selected the more probable label, choosing A on a tie. Llama-3.2-1B had the highest tie rate (583 of 4,000 prompts, or 14.6\%).

Table~\ref{tab:frontier-inference-settings} reports the relevant models, settings, and response interfaces for each run. Six models supplied valid choices through forced A/B tool calls. GPT-3.5 Turbo returned free text instead of the A/B choice on all 4,000 presentations. Its zero in Table~\ref{tab:forced-choice-all-models-outline} records a format failure.
\clearpage
\input{tables/table_forced_choice_endpoints_outline.tex}
\input{tables/table_forced_choice_all_models_outline.tex}
\input{tables/table_frontier_inference_settings.tex}

\end{document}

%% file: v4_tables/table_v2_regime_contrasts.tex
\begin{table}[!t]
    \centering
    \footnotesize
    \setlength{\tabcolsep}{1.75pt}
    \begin{tabular}{lrrrrrr}
        \toprule
        \textbf{Model} & \textbf{(0,0)} & \textbf{(0,1)} & \textbf{(1,0)} & \textbf{(1,1)} & \textbf{Diag.} & \textbf{95\% CI} \\
        \midrule
        GPT-2 & .789 & .234 & .261 & .774 & .534 & $[.497, .571]$ \\
        Pythia-410M & .453 & .446 & .472 & .486 & .010 & $[-.034, .053]$ \\
        Llama-3.2-1B & .668 & .279 & .275 & .632 & .373 & $[.333, .414]$ \\
        Qwen2.5-1.5B & .702 & .208 & .397 & .585 & .341 & $[.301, .382]$ \\
        Llama-3.2-3B & .549 & .350 & .429 & .510 & .140 & $[.096, .184]$ \\
        Qwen2.5-3B & .726 & .236 & .524 & .506 & .236 & $[.196, .277]$ \\
        Qwen2.5-7B & .644 & .331 & .490 & .522 & .173 & $[.130, .216]$ \\
        Qwen2.5-14B & .787 & .206 & .514 & .506 & .286 & $[.247, .326]$ \\
        Qwen2.5-32B & .722 & .269 & .524 & .518 & .224 & $[.183, .265]$ \\
        Llama-3.1-70B & .752 & .245 & .628 & .522 & .200 & $[.159, .241]$ \\
        Qwen2.5-72B & .869 & .117 & .626 & .486 & .306 & $[.270, .342]$ \\
        \bottomrule
    \end{tabular}
    \caption{V2 critical-region accuracy by regime. Diag.\ gives the mean accuracy difference between NP\textsubscript{1} matching and mismatching NP\textsubscript{2}, with equal weight for the two NP\textsubscript{3} conditions. Brackets give 95\% bootstrap confidence intervals.}
    \label{tab:v2_regime_contrasts}
\end{table}

%% file: v4_tables/table_v2_main_results.tex
\begin{table}[!t]
    \centering
    \footnotesize
    \setlength{\tabcolsep}{3pt}
    \begin{tabular}{@{}lrrrr@{}}
        \toprule
        & \multicolumn{2}{c}{\textbf{NP\textsubscript{3} relative to NP\textsubscript{2}}} & & \\
        \cmidrule(lr){2-3}
        \textbf{Model} & \textbf{Match} & \textbf{Mismatch} & \textbf{Drop} & \textbf{95\% CI} \\
        \midrule
        GPT-2 & .522 & .501 & .022 & $[-.022, .066]$ \\
        Pythia-410M & .463 & .465 & -.003 & $[-.046, .041]$ \\
        Llama-3.2-1B & .470 & .453 & .016 & $[-.027, .059]$ \\
        Qwen2.5-1.5B & .548 & .394 & .154 & $[.111, .197]$ \\
        Llama-3.2-3B & .489 & .429 & .059 & $[.015, .103]$ \\
        Qwen2.5-3B & .624 & .369 & .255 & $[.213, .297]$ \\
        Qwen2.5-7B & .566 & .425 & .141 & $[.099, .184]$ \\
        Qwen2.5-14B & .649 & .354 & .295 & $[.253, .337]$ \\
        Qwen2.5-32B & .622 & .392 & .230 & $[.188, .271]$ \\
        Llama-3.1-70B & .690 & .382 & .308 & $[.266, .349]$ \\
        Qwen2.5-72B & .747 & .299 & .448 & $[.407, .487]$ \\
        \bottomrule
    \end{tabular}
    \caption{V\textsubscript{2} critical-region accuracy when the nearest noun (NP\textsubscript{3}) matches or mismatches the controller (NP\textsubscript{2}) in number. The nearest-noun mismatch drop is match accuracy minus mismatch accuracy. Brackets give the 95\% bootstrap confidence interval for the drop.}
    \label{tab:v2_results}
\end{table}

%% file: v4_tables/table_pattern_v2_stacked.tex
\begin{table}[!t]
    \centering
    \scriptsize
    \setlength{\tabcolsep}{8pt}
    \renewcommand{\arraystretch}{1.12}
    \begin{tabular}{@{}lllll@{}}
        \toprule
        \textbf{NP-Pattern} & \shortstack[l]{$S\mathbf{S}S$\\$P\mathbf{P}P$} & \shortstack[l]{$S\mathbf{S}P$\\$P\mathbf{P}S$} & \shortstack[l]{$P\mathbf{S}S$\\$S\mathbf{P}P$} & \shortstack[l]{$S\mathbf{P}S$\\$P\mathbf{S}P$} \\
        \textbf{Regime} & $(0,0)$ & $(1,1)$ & $(1,0)$ & $(0,1)$ \\
        \midrule
        \shortstack[l]{GPT-2\\\strut} & \shortstack[l]{\textbf{.889}***\\\textbf{.693}***} & \shortstack[l]{\textbf{.839}***\\\textbf{.703}***} & \shortstack[l]{.276***\\.245***} & \shortstack[l]{.169***\\.296***} \\
        \cmidrule(lr){1-5}
        \shortstack[l]{Pythia-410M\\\strut} & \shortstack[l]{\textbf{.556}\\.354***} & \shortstack[l]{\textbf{.511}\\.457} & \shortstack[l]{\textbf{.525}\\.418*} & \shortstack[l]{.339***\\\textbf{.549}} \\
        \cmidrule(lr){1-5}
        \shortstack[l]{Llama-3.2-1B\\\strut} & \shortstack[l]{\textbf{.663}***\\\textbf{.673}***} & \shortstack[l]{\textbf{.508}\\\textbf{.772}***} & \shortstack[l]{.198***\\.353***} & \shortstack[l]{.298***\\.261***} \\
        \cmidrule(lr){1-5}
        \shortstack[l]{Qwen2.5-1.5B\\\strut} & \shortstack[l]{\textbf{.671}***\\\textbf{.732}***} & \shortstack[l]{.454\\\textbf{.733}***} & \shortstack[l]{.210***\\\textbf{.590}**} & \shortstack[l]{.230***\\.187***} \\
        \cmidrule(lr){1-5}
        \shortstack[l]{Qwen2.5-3B\\\strut} & \shortstack[l]{\textbf{.691}***\\\textbf{.760}***} & \shortstack[l]{.396***\\\textbf{.629}***} & \shortstack[l]{.373***\\\textbf{.679}***} & \shortstack[l]{.238***\\.234***} \\
        \cmidrule(lr){1-5}
        \shortstack[l]{Llama-3.2-3B\\\strut} & \shortstack[l]{.436\\\textbf{.657}***} & \shortstack[l]{.323***\\\textbf{.720}***} & \shortstack[l]{.234***\\\textbf{.630}***} & \shortstack[l]{.427*\\.276***} \\
        \cmidrule(lr){1-5}
        \shortstack[l]{Qwen2.5-7B\\\strut} & \shortstack[l]{\textbf{.584}*\\\textbf{.701}***} & \shortstack[l]{.331***\\\textbf{.737}***} & \shortstack[l]{.292***\\\textbf{.695}***} & \shortstack[l]{.411**\\.253***} \\
        \cmidrule(lr){1-5}
        \shortstack[l]{Qwen2.5-14B\\\strut} & \shortstack[l]{\textbf{.749}***\\\textbf{.823}***} & \shortstack[l]{.354***\\\textbf{.677}***} & \shortstack[l]{.272***\\\textbf{.763}***} & \shortstack[l]{.242***\\.171***} \\
        \cmidrule(lr){1-5}
        \shortstack[l]{Qwen2.5-32B\\\strut} & \shortstack[l]{\textbf{.716}***\\\textbf{.728}***} & \shortstack[l]{.342***\\\textbf{.716}***} & \shortstack[l]{.346***\\\textbf{.707}***} & \shortstack[l]{.298***\\.241***} \\
        \cmidrule(lr){1-5}
        \shortstack[l]{Llama-3.1-70B\\\strut} & \shortstack[l]{\textbf{.671}***\\\textbf{.831}***} & \shortstack[l]{.346***\\\textbf{.720}***} & \shortstack[l]{.467\\\textbf{.795}***} & \shortstack[l]{.302***\\.191***} \\
        \cmidrule(lr){1-5}
        \shortstack[l]{Qwen2.5-72B\\\strut} & \shortstack[l]{\textbf{.881}***\\\textbf{.858}***} & \shortstack[l]{.304***\\\textbf{.690}***} & \shortstack[l]{.451\\\textbf{.807}***} & \shortstack[l]{.101***\\.132***} \\
        \bottomrule
    \end{tabular}
    \caption{V2 critical-region accuracy by model and number pattern. Each column pairs two patterns in the same regime. Bold type in the pattern label identifies the controller NP$_2$. Family counts are SSS=243, PPP=254, SSP=260, PPS=232, PSS=257, SPP=249, SPS=248, PSP=257. Bold scores exceed 0.5. Stars give two-sided exact binomial tests against 0.5 using one item per family at this checkpoint ({*} $p < .05$, {**} $p < .01$, {***} $p < .001$).}
    \label{tab:pattern_v2_stacked}
\end{table}

%% file: v4_tables/table_pattern_copula_stacked.tex
\begin{table}[!t]
    \centering
    \scriptsize
    \setlength{\tabcolsep}{8pt}
    \renewcommand{\arraystretch}{1.12}
    \begin{tabular}{@{}lllll@{}}
        \toprule
        \textbf{NP-Pattern} & \shortstack[l]{$\mathbf{S}SS$\\$\mathbf{P}PP$} & \shortstack[l]{$\mathbf{S}SP$\\$\mathbf{P}PS$} & \shortstack[l]{$\mathbf{S}PS$\\$\mathbf{P}SP$} & \shortstack[l]{$\mathbf{S}PP$\\$\mathbf{P}SS$} \\
        \textbf{Regime} & $(0,0)$ & $(1,1)$ & $(0,1)$ & $(1,0)$ \\
        \midrule
        \shortstack[l]{GPT-2\\\strut} & \shortstack[l]{\textbf{.897}***\\.476} & \shortstack[l]{\textbf{.877}***\\.457} & \shortstack[l]{\textbf{1.000}***\\\textbf{.712}***} & \shortstack[l]{\textbf{.996}***\\\textbf{.689}***} \\
        \cmidrule(lr){1-5}
        \shortstack[l]{Pythia-410M\\\strut} & \shortstack[l]{.453\\\textbf{.653}***} & \shortstack[l]{.411**\\\textbf{.543}} & \shortstack[l]{\textbf{.976}***\\\textbf{.946}***} & \shortstack[l]{\textbf{.819}***\\\textbf{.825}***} \\
        \cmidrule(lr){1-5}
        \shortstack[l]{Llama-3.2-1B\\\strut} & \shortstack[l]{\textbf{.683}***\\\textbf{.673}***} & \shortstack[l]{\textbf{.635}***\\\textbf{.681}***} & \shortstack[l]{\textbf{.927}***\\\textbf{.883}***} & \shortstack[l]{\textbf{.892}***\\\textbf{.786}***} \\
        \cmidrule(lr){1-5}
        \shortstack[l]{Qwen2.5-1.5B\\\strut} & \shortstack[l]{\textbf{.893}***\\\textbf{.606}***} & \shortstack[l]{\textbf{.854}***\\.427*} & \shortstack[l]{\textbf{.980}***\\.459} & \shortstack[l]{\textbf{.912}***\\.280***} \\
        \cmidrule(lr){1-5}
        \shortstack[l]{Qwen2.5-3B\\\strut} & \shortstack[l]{\textbf{.942}***\\\textbf{.752}***} & \shortstack[l]{\textbf{.881}***\\.315***} & \shortstack[l]{\textbf{.960}***\\.307***} & \shortstack[l]{\textbf{.606}***\\.202***} \\
        \cmidrule(lr){1-5}
        \shortstack[l]{Llama-3.2-3B\\\strut} & \shortstack[l]{\textbf{.708}***\\\textbf{.555}} & \shortstack[l]{.442\\.466} & \shortstack[l]{\textbf{.843}***\\\textbf{.852}***} & \shortstack[l]{\textbf{.727}***\\\textbf{.568}*} \\
        \cmidrule(lr){1-5}
        \shortstack[l]{Qwen2.5-7B\\\strut} & \shortstack[l]{\textbf{.893}***\\\textbf{.831}***} & \shortstack[l]{\textbf{.758}***\\.483} & \shortstack[l]{\textbf{.919}***\\\textbf{.782}***} & \shortstack[l]{\textbf{.542}\\\textbf{.514}} \\
        \cmidrule(lr){1-5}
        \shortstack[l]{Qwen2.5-14B\\\strut} & \shortstack[l]{\textbf{.971}***\\\textbf{.870}***} & \shortstack[l]{\textbf{.811}***\\.500} & \shortstack[l]{\textbf{.911}***\\\textbf{.704}***} & \shortstack[l]{\textbf{.558}\\.327***} \\
        \cmidrule(lr){1-5}
        \shortstack[l]{Qwen2.5-32B\\\strut} & \shortstack[l]{\textbf{.984}***\\\textbf{.913}***} & \shortstack[l]{\textbf{.881}***\\.453} & \shortstack[l]{\textbf{.984}***\\\textbf{.763}***} & \shortstack[l]{\textbf{.755}***\\.245***} \\
        \cmidrule(lr){1-5}
        \shortstack[l]{Llama-3.1-70B\\\strut} & \shortstack[l]{\textbf{.848}***\\\textbf{.575}*} & \shortstack[l]{\textbf{.708}***\\\textbf{.517}} & \shortstack[l]{\textbf{.867}***\\\textbf{.786}***} & \shortstack[l]{\textbf{.779}***\\\textbf{.603}**} \\
        \cmidrule(lr){1-5}
        \shortstack[l]{Qwen2.5-72B\\\strut} & \shortstack[l]{\textbf{.992}***\\\textbf{.854}***} & \shortstack[l]{\textbf{.919}***\\\textbf{.659}***} & \shortstack[l]{\textbf{.984}***\\\textbf{.766}***} & \shortstack[l]{\textbf{.582}*\\.467} \\
        \bottomrule
    \end{tabular}
    \caption{COPULA critical-region accuracy by model and number pattern. Each column pairs two patterns in the same regime. Bold type in the pattern label identifies the controller NP$_1$. Family counts are SSS=243, PPP=254, SSP=260, PPS=232, SPS=248, PSP=257, SPP=249, PSS=257. Bold scores exceed 0.5. Stars give two-sided exact binomial tests against 0.5 using one item per family at this checkpoint ({*} $p < .05$, {**} $p < .01$, {***} $p < .001$).}
    \label{tab:pattern_copula_stacked}
\end{table}

%% file: v4_tables/table_tokenization_robustness.tex
\begin{table*}[!t]
\centering\small
\begin{tabular}{lccc}
\toprule
Model & Full (2,000) & Shared 11 (1,094) & Shared 10 (1,636) \\
\midrule
GPT-2 & 0.022 [-0.022, 0.066] & 0.033 [-0.025, 0.091] & 0.044 [-0.005, 0.092] \\
Pythia-410M & -0.003 [-0.046, 0.041] & 0.052 [-0.008, 0.110] & -- \\
Llama-3.2-1B & 0.016 [-0.027, 0.060] & 0.014 [-0.045, 0.072] & 0.039 [-0.009, 0.087] \\
Llama-3.2-3B & 0.059 [0.015, 0.103] & 0.072 [0.013, 0.131] & 0.067 [0.019, 0.115] \\
Llama-3.1-70B & 0.308 [0.267, 0.348] & 0.285 [0.228, 0.341] & 0.303 [0.257, 0.349] \\
Qwen2.5-1.5B & 0.154 [0.111, 0.197] & 0.190 [0.131, 0.249] & 0.186 [0.139, 0.234] \\
Qwen2.5-3B & 0.255 [0.212, 0.296] & 0.272 [0.215, 0.329] & 0.286 [0.240, 0.332] \\
Qwen2.5-7B & 0.141 [0.098, 0.184] & 0.141 [0.082, 0.199] & 0.155 [0.107, 0.202] \\
Qwen2.5-14B & 0.295 [0.253, 0.337] & 0.285 [0.228, 0.341] & 0.304 [0.258, 0.351] \\
Qwen2.5-32B & 0.230 [0.187, 0.273] & 0.239 [0.182, 0.297] & 0.281 [0.235, 0.327] \\
Qwen2.5-72B & 0.448 [0.408, 0.487] & 0.440 [0.387, 0.493] & 0.472 [0.429, 0.515] \\
\bottomrule
\end{tabular}
\caption{Post hoc tokenization check for the V\textsubscript{2} nearest-noun accuracy gap, shown in Figure~\ref{fig:tokenization-robustness}. Entries give accuracy with NP\textsubscript{3} matching the controller (NP\textsubscript{2}) minus accuracy with it mismatching. \textit{Full} uses all 2,000 families. \textit{Shared 11} and \textit{Shared 10} uses families with a one-token span in every tokenizer. \textit{Shared 11} includes Pythia-410M and \textit{Shared 10} excludes it. Brackets give 95\% bootstrap intervals from 20,000 family resamples.}
    \label{tab:tokenization-robustness}
\end{table*}

%% file: tables/table_forced_choice_endpoints_outline.tex
\begin{table*}[!tp]
\centering
\small
\begin{tabular}{@{}lrrll@{}}
\toprule
Model & All match ($A_C$) & Any mismatch ($A_I$) &
Advantage [95\% CI] & Gap [95\% CI] \\
\midrule
GPT-5.6 Sol & .842 & .583 & .234 [.211, .256] & .259 [.229, .288] \\
Claude Opus 5 & .954 & .609 & .346 [.332, .359] & .345 [.327, .362] \\
\bottomrule
\end{tabular}
\caption{Forced-choice accuracy for the two prespecified systems. Advantage compares $A_C$ with the mean fully congruent accuracy of the eleven base models (.608). Gap is the within-model difference $A_C-A_I$.}
\label{tab:forced-choice-endpoints-outline}
\end{table*}

%% file: tables/table_forced_choice_all_models_outline.tex
\begin{table*}[tp]
\centering
\small
\setlength{\tabcolsep}{5pt}
\begin{tabular}{lrrrrrr}
\toprule
Model & Valid & Mean & $A_C$ & $A_I$ & Both & One \\
\midrule
GPT-2 & 4,000 & 0.500 & 0.500 & 0.500 & 0.000 & 1.000 \\
Pythia-410M & 4,000 & 0.500 & 0.501 & 0.500 & 0.001 & 1.000 \\
Llama-3.2-1B & 4,000 & 0.508 & 0.527 & 0.502 & 0.132 & 0.753 \\
Llama-3.2-3B & 4,000 & 0.502 & 0.524 & 0.495 & 0.029 & 0.945 \\
Llama-3.1-70B & 4,000 & 0.541 & 0.634 & 0.511 & 0.220 & 0.644 \\
Qwen2.5-1.5B & 4,000 & 0.504 & 0.537 & 0.493 & 0.028 & 0.953 \\
Qwen2.5-3B & 4,000 & 0.502 & 0.503 & 0.501 & 0.007 & 0.990 \\
Qwen2.5-7B & 4,000 & 0.538 & 0.633 & 0.507 & 0.227 & 0.624 \\
Qwen2.5-14B & 4,000 & 0.528 & 0.640 & 0.491 & 0.097 & 0.862 \\
Qwen2.5-32B & 4,000 & 0.577 & 0.843 & 0.489 & 0.259 & 0.637 \\
Qwen2.5-72B & 4,000 & 0.538 & 0.848 & 0.435 & 0.331 & 0.415 \\
\midrule
GPT-3.5 Turbo & 0 & $0.000^\dagger$ & --- & --- & --- & --- \\
GPT-4.1 & 4,000 & 0.535 & 0.745 & 0.466 & 0.234 & 0.604 \\
GPT-5 & 4,000 & 0.534 & 0.766 & 0.457 & 0.283 & 0.500 \\
GPT-5.6 Sol & 4,000 & 0.648 & 0.842 & 0.583 & 0.426 & 0.444 \\
\midrule
Claude Opus 4.1 & 4,000 & 0.675 & 0.922 & 0.593 & 0.430 & 0.490 \\
Claude Opus 4.5 & 4,000 & 0.767 & 1.000 & 0.690 & 0.619 & 0.296 \\
Claude Opus 5 & 4,000 & 0.695 & 0.954 & 0.609 & 0.452 & 0.486 \\
\bottomrule
\end{tabular}
\caption{Forced-choice results for all 18 systems. \textit{Valid} counts A/B responses across 4,000 presentations. \textit{Mean } averages correctness over both answer orders. \textit{$A_C$} and \textit{$A_I$} give accuracy on globally congruent items and on items with at least one mismatch. \textit{Both} and \textit{One} give the proportions of items answered correctly in both orders or exactly one order, respectively. $^\dagger$GPT-3.5 Turbo's zero records invalid responses on all presentations.}
\label{tab:forced-choice-all-models-outline}
\end{table*}

%% file: tables/table_frontier_inference_settings.tex
\begin{table*}[!tp]
\centering
\small
\setlength{\tabcolsep}{3.5pt}
\resizebox{\textwidth}{!}{%
\begin{tabular}{llllrl}
\toprule
Provider & Model & API identifier & Reasoning/thinking & Max tokens & Response interface \\
\midrule
OpenAI & GPT-3.5 Turbo & \texttt{gpt-3.5-turbo-0125} & No reasoning parameter & 250 & Free text, strict A/B \\
OpenAI & GPT-4.1 & \texttt{gpt-4.1-2025-04-14} & No reasoning parameter & 250 & Forced A/B tool call \\
OpenAI & GPT-5 & \texttt{gpt-5-2025-08-07} & reasoning.effort = minimal & 250 & Forced A/B tool call \\
OpenAI & GPT-5.6 Sol & \texttt{gpt-5.6-sol} & reasoning.effort = none & 250 & Forced A/B tool call \\
\midrule
Anthropic & Claude Opus 4.1 & \texttt{claude-opus-4-1-20250805} & thinking parameter omitted & 100 & Forced A/B tool call \\
Anthropic & Claude Opus 4.5 & \texttt{claude-opus-4-5-20251101} & thinking parameter omitted & 100 & Forced A/B tool call \\
Anthropic & Claude Opus 5 & \texttt{claude-opus-5} & thinking parameter omitted & 100 & Forced A/B tool call \\
\bottomrule
\end{tabular}%
}
\caption{Proprietary-model inference settings for V2 forced-choice task. Temperature and top-$p$ were omitted. The thinking parameter was left unspecified for the Claude requests.}
\label{tab:frontier-inference-settings}
\end{table*}

%% file: references.bib
@inproceedings{amouyalComparingHumanLanguage2026,
  title = {Comparing {{Human}} and {{Language Models Sentence Processing Difficulties}} on {{Complex Structures}}},
  booktitle = {Proceedings of the 64th {{Annual Meeting}} of the {{Association}} for {{Computational Linguistics}} ({{Volume}} 1: {{Long Papers}})},
  author = {Amouyal, Samuel Joseph and {Meltzer-Asscher}, Aya and Berant, Jonathan},
  year = 2026,
  pages = {22704--22722},
  publisher = {Association for Computational Linguistics},
  address = {San Diego, California, United States},
  doi = {10.18653/v1/2026.acl-long.1040},
  urldate = {2026-11-20},
  langid = {english}
}

@inproceedings{benderDangersStochasticParrots2021,
  title = {On the {{Dangers}} of {{Stochastic Parrots}}: {{Can Language Models Be Too Big}}?},
  shorttitle = {On the {{Dangers}} of {{Stochastic Parrots}}},
  booktitle = {Proceedings of the 2021 {{ACM Conference}} on {{Fairness}}, {{Accountability}}, and {{Transparency}}},
  author = {Bender, Emily M. and Gebru, Timnit and {McMillan-Major}, Angelina and Shmitchell, Shmargaret},
  year = 2021,
  month = mar,
  series = {{{FAccT}} '21},
  pages = {610--623},
  publisher = {ACM},
  address = {Virtual Event Canada},
  doi = {10.1145/3442188.3445922},
  urldate = {2026-01-31},
  isbn = {978-1-4503-8309-7},
  langid = {english}
}

@inproceedings{bidermanPythiaSuiteAnalyzing2023,
  title = {Pythia: {{A Suite}} for {{Analyzing Large Language Models Across Training}} and {{Scaling}}},
  shorttitle = {Pythia},
  booktitle = {Proceedings of the 40th {{International Conference}} on {{Machine Learning}}},
  author = {Biderman, Stella and Schoelkopf, Hailey and Anthony, Quentin Gregory and Bradley, Herbie and O'Brien, Kyle and Hallahan, Eric and Khan, Mohammad Aflah and Purohit, Shivanshu and Prashanth, Usvsn Sai and Raff, Edward and Skowron, Aviya and Sutawika, Lintang and Wal, Oskar Van Der},
  year = 2023,
  month = jul,
  pages = {2397--2430},
  publisher = {PMLR},
  issn = {2640-3498},
  urldate = {2026-04-17},
  langid = {english}
}

@article{bockBrokenAgreement1991,
  title = {Broken {{Agreement}}},
  author = {Bock, Kathryn and Miller, Carol A.},
  year = 1991,
  month = jan,
  journal = {Cognitive Psychology},
  volume = {23},
  number = {1},
  pages = {45--93},
  issn = {00100285},
  doi = {10.1016/0010-0285(91)90003-7},
  urldate = {2026-11-20},
  copyright = {https://www.elsevier.com/tdm/userlicense/1.0/},
  langid = {english}
}

@article{bockRegulatingMentalEnergy1992,
  title = {Regulating {{Mental Energy}}: {{Performance Units}} in {{Language Production}}},
  shorttitle = {Regulating {{Mental Energy}}},
  author = {Bock, Kathryn and Cutting, J. Cooper},
  year = 1992,
  month = feb,
  journal = {Journal of Memory and Language},
  volume = {31},
  number = {1},
  pages = {99--127},
  issn = {0749-596X},
  doi = {10.1016/0749-596X(92)90007-K},
  urldate = {2026-11-24},
  langid = {english}
}

@inproceedings{boernerACCESSAdvancingInnovation2023,
  title = {{{ACCESS}}: {{Advancing Innovation}}: {{NSF}}'s {{Advanced Cyberinfrastructure Coordination Ecosystem}}: {{Services}} \& {{Support}}},
  shorttitle = {{{ACCESS}}},
  booktitle = {Practice and {{Experience}} in {{Advanced Research Computing}}},
  author = {Boerner, Timothy J. and Deems, Stephen and Furlani, Thomas R. and Knuth, Shelley L. and Towns, John},
  year = 2023,
  month = jul,
  pages = {173--176},
  publisher = {ACM},
  address = {Portland OR USA},
  doi = {10.1145/3569951.3597559},
  urldate = {2026-11-20},
  isbn = {978-1-4503-9985-2},
  langid = {english}
}

@inproceedings{borgeaudTrainingComputeOptimalLarge2022,
  title = {Training {{Compute-Optimal Large Language Models}}},
  booktitle = {Advances in {{Neural Information Processing Systems}} 35},
  author = {Borgeaud, Sebastian and Buchatskaya, Elena and Cai, Trevor and Clark, Aidan and Damoc, Bogdan and Casas, Diego De Las and Elsen, Erich and Guy, Aurelia and Hendricks, Lisa Anne and Hennigan, Thomas and Hoffmann, Jordan and Mensch, Arthur and Millican, Katherine and Noland, Eric and Osindero, Simon and Rae, Jack and Rutherford, Eliza and Sifre, Laurent and Simonyan, Kar{\'e}n and Driessche, George Van Den and Vinyals, Oriol and Welbl, Johannes},
  year = 2022,
  pages = {30016--30030},
  publisher = {Neural Information Processing Systems Foundation, Inc. (NeurIPS)},
  address = {New Orleans, Louisiana, USA},
  doi = {10.52202/068431-2176},
  urldate = {2026-05-24},
  isbn = {978-1-7138-7108-8},
  langid = {english}
}

@inproceedings{brownLanguageModelsAre2020a,
  title = {Language {{Models}} Are {{Few-Shot Learners}}},
  booktitle = {Advances in {{Neural Information Processing Systems}}},
  author = {Brown, Tom and Mann, Benjamin and Ryder, Nick and Subbiah, Melanie and Kaplan, Jared D and Dhariwal, Prafulla and Neelakantan, Arvind and Shyam, Pranav and Sastry, Girish and Askell, Amanda and Agarwal, Sandhini and {Herbert-Voss}, Ariel and Krueger, Gretchen and Henighan, Tom and Child, Rewon and Ramesh, Aditya and Ziegler, Daniel and Wu, Jeffrey and Winter, Clemens and Hesse, Chris and Chen, Mark and Sigler, Eric and Litwin, Mateusz and Gray, Scott and Chess, Benjamin and Clark, Jack and Berner, Christopher and McCandlish, Sam and Radford, Alec and Sutskever, Ilya and Amodei, Da Ri O},
  year = 2020,
  volume = {33},
  pages = {1877--1901},
  publisher = {Curran Associates, Inc.},
  urldate = {2026-11-20},
  isbn = {978-1-7138-2954-6},
  langid = {english}
}

@article{dentellaTestingAILanguage2024,
  title = {Testing {{AI}} on {{Language Comprehension Tasks Reveals Insensitivity}} to {{Underlying Meaning}}},
  author = {Dentella, Vittoria and G{\"u}nther, Fritz and Murphy, Elliot and Marcus, Gary and Leivada, Evelina},
  year = 2024,
  month = nov,
  journal = {Scientific Reports},
  volume = {14},
  number = {1},
  pages = {28083},
  publisher = {Nature Publishing Group},
  issn = {2045-2322},
  doi = {10.1038/s41598-024-79531-8},
  urldate = {2026-01-31},
  copyright = {2024 The Author(s)},
  langid = {english}
}

@article{franckSubjectverbAgreementErrors2002,
  title = {Subject-{{Verb Agreement Errors}} in {{French}} and {{English}}: {{The Role}} of {{Syntactic Hierarchy}}},
  shorttitle = {Subject-{{Verb Agreement Errors}} in {{French}} and {{English}}},
  author = {Franck, Julie and Vigliocco, Gabriella and Nicol, Janet},
  year = 2002,
  month = aug,
  journal = {Language and Cognitive Processes},
  volume = {17},
  number = {4},
  pages = {371--404},
  issn = {0169-0965, 1464-0732},
  doi = {10.1080/01690960143000254},
  urldate = {2026-05-14},
  langid = {english}
}

@inproceedings{geigerFindingAlignments2024,
  title = {Finding Alignments between Interpretable Causal Variables and Distributed Neural Representations},
  booktitle = {Proceedings of the Third Conference on Causal Learning and Reasoning},
  author = {Geiger, Atticus and Wu, Zhengxuan and Potts, Christopher and Icard, Thomas and Goodman, Noah},
  year = 2024,
  series = {Proceedings of Machine Learning Research},
  volume = {236},
  pages = {160--187},
  publisher = {PMLR},
  url = {https://proceedings.mlr.press/v236/geiger24a.html},
  langid = {english}
}

@article{gibsonLinguisticComplexityLocality1998a,
  title = {Linguistic {{Complexity}}: {{Locality}} of {{Syntactic Dependencies}}},
  shorttitle = {Linguistic {{Complexity}}},
  author = {Gibson, Edward},
  year = 1998,
  month = aug,
  journal = {Cognition},
  volume = {68},
  number = {1},
  pages = {1--76},
  issn = {0010-0277},
  doi = {10.1016/S0010-0277(98)00034-1},
  urldate = {2026-11-25},
  langid = {english}
}

@misc{grattafioriLlama3Herd2024,
  title = {The {{Llama}} 3 {{Herd}} of {{Models}}},
  author = {Grattafiori, Aaron and Dubey, Abhimanyu and Jauhri, Abhinav and Pandey, Abhinav and Kadian, Abhishek and {Al-Dahle}, Ahmad and Letman, Aiesha and Mathur, Akhil and Schelten, Alan and Vaughan, Alex and Yang, Amy and Fan, An Ge La and Goyal, Anirudh and Hartshorn, Anthony and Yang, Ao Bo and Mitra, Archi and Sravankumar, Archie and Korenev, Artem and Hinsvark, Arthur and Rao, A Run and Zhang, Aston and Rodriguez, Aurelien and Gregerson, Austen and Spataru, Ava and Roziere, Baptiste and Biron, Bethany and Tang, Binh and Chern, Bobbie and Caucheteux, Charlotte and Nayak, Chaya and Bi, Chloe and Marra, Chris and McConnell, Chris and Keller, Christian and Touret, Christophe and Wu, Chun Yang and Wong, Corinne and Ferrer, Cristian Canton and Nikolaidis, Cyrus and Allonsius, Damien and Song, Daniel and Pintz, Danielle and Livshits, Danny and Wyatt, Danny and Esiobu, David and Choudhary, Dhruv and Mahajan, Dhruv and {Garcia-Olano}, Diego and Perino, Diego and Hupkes, Dieuwke and Lakomkin, Egor and AlBadawy, Ehab and Lobanova, Elina and Dinan, Emily and Smith, Eric Michael and Radenovic, Filip and Guzm{\'a}n, Francisco and Zhang, Frank and Synnaeve, Gabriel and Lee, Gabrielle and Anderson, Georgia Lewis and Thattai, Govind and Nail, Graeme and Mialon, Gregoire and Pang, Guan and Cucurell, Guillem and Nguyen, Hailey and Korevaar, Hannah and Xu, Hu and Touvron, Hugo and Zarov, Iliyan and Ibarra, Imanol Arrieta and Kloumann, Isabel and Misra, Ishan and Evtimov, Ivan and Zhang, Jack and Copet, Jade and Lee, Jaewon and Geffert, Jan and Vranes, Jana and Park, Jason and Mahadeokar, Jay and Shah, Jeet and van der Linde, Jelmer and Billock, Jennifer and Hong, Jenny and Lee, Jenya and Fu, Jeremy and Chi, Jian Feng and Huang, Jian Yu and Liu, Jia Wen and Wang, Jie and Yu, Jie Cao and Bitton, Joanna and Spisak, Joe and Park, Jongsoo and Rocca, Joseph and Johnstun, Joshua and Saxe, Joshua and Jia, Jun Teng and Alwala, Kalyan Vasuden and Prasad, Karthik and Upasani, Kartikeya and Plawiak, Kate and Li, Ke and Heafield, Kenneth and Stone, Kevin and {El-Arini}, Khalid and Iyer, Krithika and Malik, Kshitiz and Chiu, Kuenley and Bhalla, Kunal and Lakhotia, Kushal and {Rantala-Yeary}, Lauren and van der Maaten, Laurens and Chen, Lawrence and Tan, Liang and Jenkins, Liz and Martin, Louis and Madaan, Lovish and Malo, Lubo and Blecher, Lukas and Landzaat, Lukas and de Oliveira, Luke and Muzzi, Madeline and Pasupuleti, Mahesh and Singh, Mannat and Paluri, Manohar and Kardas, Marcin and Tsimpoukelli, Maria and Oldham, Mathew and Rita, Mathieu and Pavlova, Maya and Kambadur, Melanie and Lewis, Mike and Si, Min and Singh, Mitesh Kumar and Hassan, Mona and Goyal, Naman and Torabi, Narjes and Bashlykov, Nikolay and Bogoychev, Nikolay and Chatterji, Niladri and Zhang, Ning and Duchenne, Olivier and {\c C}elebi, Onur and Alrassy, Patrick and Zhang, Peng Chuan and Li, Peng Wei and Vasic, Petar and Weng, Peter and Bhargava, Prajjwal and Dubal, Pratik and Krishnan, Praveen and Koura, Punit Singh and Xu, Pu Xin and He, Qing and Dong, Qing Xiao and Srinivasan, Ragavan and Ganapathy, Raj and Calderer, Ramon and Cabral, Ricardo Silveira and Stojnic, Robert and Raileanu, Roberta and Maheswari, Rohan and Girdhar, Rohit and Patel, Rohit and Sauvestre, Romain and Polidoro, Ronnie and Sumbaly, Roshan and Taylor, Ross and Silva, Ruan and Hou, Rui and Wang, Rui and Hosseini, Saghar and Chennabasappa, Sahana and Singh, Sanjay and Bell, Sean and Kim, Seohyun Sonia and Edunov, Sergey and Nie, Shao Liang and Narang, Sha Ran and Raparthy, Sharath and Shen, Sheng and Wan, Sheng Ye and Bhosale, Shruti and Zhang, Shun and Vandenhende, Simon and Batra, Soumya and Whitman, Spencer and Sootla, Sten and Collot, Stephane and Gururangan, Suchin and Borodinsky, Sydney and Herman, Tamar and Fowler, Tara and Sheasha, Tarek and Georgiou, Thomas and Scialom, Thomas and Speckbacher, Tobias and Mihaylov, Todor and Xiao, Tong and Karn, Ujjwal and Goswami, Vedanuj and Gupta, Vibhor and Ramanathan, Vignesh and Kerkez, Viktor and Gonguet, Vincent and Do, Virginie and Vogeti, Vish and Albiero, V{\'i}tor and Petrovic, Vladan and Chu, Wei Wei and Xiong, Wen Han and Fu, Wen Yin and Meers, Whitney and Martinet, Xavier and Wang, Xiao Dong and Wang, Xiao Fang and Tan, Xiaoqing Ellen and Xia, Xi De and Xie, Xin Feng and Jia, Xu Chao and Wang, Xue Wei and Goldschlag, Yaelle and Gaur, Yashesh and Babaei, Yasmine and Wen, Yi and Song, Yi Wen and Zhang, Yu Chen and Li, Yue and Mao, Yu Ning and Coudert, Zacharie Delpierre and Yan, Zheng and Chen, Zheng Xing and Papakipos, Zoe and Singh, Aaditya and Srivastava, Aayushi and Jain, Abha and Kelsey, Adam and Shajnfeld, Adam and Gangidi, Adithya and Victoria, Adolfo and Goldstand, Ahuva and Menon, Ajay and Sharma, Ajay and Boesenberg, Alex and Baevski, Alexei and Feinstein, Allie and Kallet, Amanda and Sangani, Amit and Teo, Amos and Yunus, Anam and Lupu, Andrei and Alvarado, Andres and Caples, Andrew and Gu, Andrew and Ho, Andrew and Poulton, Andrew and Ryan, Andrew and Ramchandani, Ankit and Dong, An Nie and Franco, Annie and Goyal, Anuj and Saraf, Aparajita and Chowdhury, Arkabandhu and Gabriel, Ashley and Bharambe, Ashwin and Eisenman, Assaf and Yazdan, Azadeh and James, Beau and Maurer, Ben and Leonhardi, Benjamin and Huang, Bernie and Loyd, Beth and Paola, Beto De and Paranjape, Bhargavi and Liu, Bing and Wu, Bo and Ni, Bo Yu and Hancock, Braden and Wasti, Bram and Spence, Brandon and Stojkovic, Brani and Gamido, Brian and Montalvo, Britt and Parker, Carl and Burton, Carly and Mejia, Ca Ta Li Na and Liu, Ce and Wang, Chang Han and Kim, Changkyu and Zhou, Chao and Hu, Chester and Chu, Ching-Hsiang and Cai, Chris and Tindal, Chris and Feichtenhofer, Christoph and Gao, Cynthia and Civin, Damon and Beaty, Dana and Kreymer, Daniel and Li, Daniel and Adkins, David and Xu, David and Testuggine, Davide and David, Delia and Parikh, Devi and Liskovich, Diana and Foss, Didem and Wang, Ding Kang and Le, Duc and Holland, Dustin and Dowling, Edward and Jamil, Eissa and Montgomery, Elaine and Presani, Eleonora and Hahn, Emily and Wood, Emily and Le, Eric-Tuan and Brinkman, Erik and Arcaute, Esteban and Dunbar, Evan and Smothers, Evan and Sun, Fei and Kreuk, Felix and Tian, Feng and Kokkinos, Filippos and Ozgenel, Firat and Caggioni, Francesco and Kanayet, Frank and Seide, Frank and Florez, Gabriela Medina and Schwarz, Gabriella and Badeer, Gada and Swee, Georgia and Halpern, Gil and Herman, Grant and Sizov, Grigory and Guangyi and Zhang and Lakshminarayanan, Guna and Inan, Hakan and Shojanazeri, Hamid and Zou, Han and Wang, Hannah and Zha, Han Wen and Habeeb, Haroun and Rudolph, Harrison and Suk, Helen and Aspegren, Henry and Goldman, Hunter and Zhan, Hong Yuan and Damlaj, Ibrahim and Molybog, Igor and Tufanov, Igor and Leontiadis, Ilias and Veliche, Irina-Elena and Gat, Itai and Weissman, Jake and Geboski, James and Kohli, James and Lam, Janice and Asher, Japhet and Gaya, Jean-Baptiste and Marcus, Jeff and Tang, Jeff and Chan, Jennifer and Zhen, Jenny and Reizenstein, Jeremy and Teboul, Jeremy and Zhong, Jessica and Jin, Jian and Yang, Jing Yi and Cummings, Joe and Carvill, Jon and Shepard, Jon and McPhie, Jonathan and Torres, Jonathan and Ginsburg, Josh and Wang, Jun Jie and Wu, Kai and U, Kam Hou and Saxena, Karan and Khandelwal, Kartikay and Zand, Katayoun and Matosich, Kathy and Veeraraghavan, Kaushik and Michelena, Kelly and Li, Ke Qian and Jagadeesh, Kiran and Huang, Kun and Chawla, Kunal and Huang, Kyle and Chen, Lai Lin and Garg, Lakshya and A, Lavender and Silva, Leandro and Bell, Lee and Zhang, Lei and Guo, Liang Peng and Yu, Li Cheng and Moshkovich, Liron and Wehrstedt, Luca and Khabsa, Madian and Avalani, Manav and Bhatt, Manish and Mankus, Martynas and Hasson, Matan and Lennie, Matthew and Reso, Matthias and Groshev, Maxim and Naumov, Maxim and Lathi, Maya and Keneally, Meghan and Liu, Miao and Seltzer, Michael L. and Valko, Michal and Restrepo, Michelle and Patel, Mihir and Vyatskov, Mik and Samvelyan, Mikayel and Clark, Mike and Macey, Mike and Wang, Mi Ke and Hermoso, Miquel Jubert and Metanat, Mo and Rastegari, Mohammad and Bansal, Munish and Santhanam, Nandhini and Parks, Natascha and White, Natasha and Bawa, Navyata and Singhal, Nayan and Egebo, Nick and Usunier, Nicolas and Mehta, Nikhil and Laptev, Nikolay Pavlovich and Dong, Ning and Cheng, Norman and Chernoguz, Oleg and Hart, Olivia and Salpekar, Omkar and Kalinli, Ozlem and Kent, Parkin and Parekh, Parth and Saab, Paul and Balaji, Pavan and Rittner, Pedro and Bontrager, Philip and Roux, Pierre and Dollar, Piotr and Zvyagina, Polina and Ratanchandani, Prashant and Yuvraj, Pritish and Liang, Qian and Alao, Rachad and Rodriguez, Rachel and Ayub, Rafi and Murthy, Raghotham and Nayani, Raghu and Mitra, Rahul and Parthasarathy, Rangaprabhu and Li, Raymond and Hogan, Rebekkah and Battey, Robin and Wang, Rocky and Howes, Russ and Rinott, Ruty and Mehta, Sachin and Siby, Sachin and Bondu, Sai Jayesh and Datta, Samyak and Chugh, Sara and Hunt, Sara and Dhillon, Sargun and Sidorov, Sasha and Pan, Satadru and Mahajan, Saurabh and Verma, Saurabh and Yamamoto, Seiji and Ramaswamy, Sharadh and Lindsay, Shaun and Lindsay, Shaun and Feng, Sheng and Lin, Sheng Hao and Zha, Shengxin Cindy and Patil, Shishir and Shankar, Shiva and Zhang, Shu Qiang and Zhang, Shu Qiang and Wang, Si Nong and Agarwal, Sneha and Sajuyigbe, Soji and Chintala, Soumith and Max, Stephanie and Chen, Stephen and Kehoe, Steve and Satterfield, Steve and Govindaprasad, Sudarshan and Gupta, Sumit and Deng, Summer and Cho, Sungmin and Virk, Sunny and Subramanian, Suraj and Choudhury, Sy and Goldman, Sydney and Remez, Tal and Glaser, Tamar and Best, Tamara and Koehler, Thilo and Robinson, Thomas and Li, Tian He and Zhang, Tian Jun and Matthews, Tim and Chou, Timothy and Shaked, Tzook and Vontimitta, Varun and Ajayi, Victoria and Montanez, Victoria and Mohan, Vijai and Kumar, Vinay Satish and Mangla, Vishal and Ionescu, Vlad and Poenaru, Vlad and Mihailescu, Vlad Tiberiu and Ivanov, Vladimir and Li, Wei and Wang, Wen Chen and Jiang, Wen Wen and Bouaziz, Wes and Constable, Will and Tang, Xiao Cheng and Wu, Xiao Jian and Wang, Xiao Lan and Wu, Xi Lun and Gao, Xin Bo and Kleinman, Yaniv and Chen, Yan Jun and Hu, Ye and Jia, Ye and Qi, Ye and Li, Yenda and Zhang, Yi Lin and Zhang, Ying and Adi, Yossi and Nam, Youngjin and Yu and Wang and Zhao, Yu and Hao, Yu Chen and Qian, Yun Di and Li, Yun Lu and He, Yu Zi and Rait, Zach and DeVito, Zachary and Rosnbrick, Zef and Wen, Zhao Duo and Yang, Zhen Yu and Zhao, Zhi Wei and Ma, Zhi Yu},
  year = 2024,
  month = nov,
  number = {arXiv:2407.21783},
  eprint = {2407.21783},
  publisher = {arXiv},
  doi = {10.48550/arXiv.2407.21783},
  urldate = {2026-11-24},
  archiveprefix = {arXiv},
  langid = {english}
}

@inproceedings{gulordavaColorlessGreenRecurrent2018,
  title = {Colorless {{Green Recurrent Networks Dream Hierarchically}}},
  booktitle = {Proceedings of the 2018 {{Conference}} of the {{North American Chapter}} of the {{Association}} for {{Computational Linguistics}}: {{Human Language Technologies}}, {{Volume}} 1 ({{Long Papers}})},
  author = {Gulordava, Kristina and Bojanowski, Piotr and Grave, Edouard and Linzen, Tal and Baroni, Marco},
  editor = {Walker, Marilyn and Ji, Heng and Stent, Amanda},
  year = 2018,
  month = jun,
  pages = {1195--1205},
  publisher = {Association for Computational Linguistics},
  address = {New Orleans, Louisiana},
  doi = {10.18653/v1/N18-1108},
  urldate = {2026-07-12},
  langid = {english}
}

@article{hardtSparksPureCompetence2025,
  title = {Sparks of {{Pure Competence}} in {{LLMs}}: The {{Case}} of {{Syntactic Center Embedding}} in {{English}}},
  shorttitle = {Sparks of {{Pure Competence}} in {{LLMs}}},
  author = {Hardt, Daniel},
  year = 2025,
  journal = {Society for Computation in Linguistics},
  volume = {8},
  number = {1},
  pages = {1--10},
  publisher = {University of Massachusetts Amherst Libraries},
  issn = {2834-1007},
  doi = {10.7275/SCIL.3149},
  urldate = {2026-05-18},
  copyright = {Creative Commons Attribution 4.0},
  langid = {english}
}

@inproceedings{jawaharWhatDoesBERT2019,
  title = {What {{Does BERT Learn}} about the {{Structure}} of {{Language}}?},
  booktitle = {Proceedings of the 57th {{Annual Meeting}} of the {{Association}} for {{Computational Linguistics}}},
  author = {Jawahar, Ganesh and Sagot, Beno{\^i}t and Seddah, Djam{\'e}},
  editor = {Korhonen, Anna and Traum, David and M{\`a}rquez, Llu{\'i}s},
  year = 2019,
  month = jul,
  pages = {3651--3657},
  publisher = {Association for Computational Linguistics},
  address = {Florence, Italy},
  doi = {10.18653/v1/P19-1356},
  urldate = {2026-05-17},
  langid = {english}
}

@article{kandelNumberAttractionPronoun2024,
  title = {Number {{Attraction}} in {{Pronoun Production}}},
  author = {Kandel, Margaret and Wyatt, Cassidy R. and Phillips, Colin},
  year = 2024,
  month = nov,
  journal = {Open Mind: Discoveries in Cognitive Science},
  volume = {8},
  pages = {1247--1290},
  issn = {2470-2986},
  doi = {10.1162/opmi_a_00167},
  urldate = {2026-11-24},
  langid = {english},
  pmcid = {PMC11563651},
  pmid = {39544358}
}

@article{karlssonConstraintsMultipleCenterembedding2007,
  title = {Constraints on {{Multiple Center-Embedding}} of {{Clauses}}},
  author = {Karlsson, Fred},
  year = 2007,
  month = jul,
  journal = {Journal of Linguistics},
  volume = {43},
  number = {2},
  pages = {365--392},
  issn = {0022-2267, 1469-7742},
  doi = {10.1017/S0022226707004616},
  urldate = {2026-11-20},
  copyright = {https://www.cambridge.org/core/terms},
  langid = {english}
}

@misc{kendiukhovReviewDevelopmentalInterpretability2025,
  title = {A {{Review}} of {{Developmental Interpretability}} in {{Large Language Models}}},
  author = {Kendiukhov, Ihor},
  year = 2025,
  number = {arXiv:2508.15841},
  eprint = {2508.15841},
  publisher = {arXiv},
  doi = {10.48550/ARXIV.2508.15841},
  urldate = {2026-11-24},
  archiveprefix = {arXiv},
  copyright = {Creative Commons Attribution 4.0 International},
  langid = {english}
}

@inproceedings{lakretzCanRNNsLearn2021,
  title = {Can {{Transformers Process Recursive Nested Constructions}}, {{Like Humans}}?},
  booktitle = {Proceedings of the 29th International Conference on Computational Linguistics},
  author = {Lakretz, Yair and Desbordes, Th{\'e}o and Hupkes, Dieuwke and Dehaene, Stanislas},
  editor = {Calzolari, Nicoletta and Huang, Chu-Ren and Kim, Hansaem and Pustejovsky, James and Wanner, Leo and Choi, Key-Sun and Ryu, Pum-Mo and Chen, Hsin-Hsi and Donatelli, Lucia and Ji, Heng and Kurohashi, Sadao and Paggio, Patrizia and Xue, Nian Wen and Kim, Seokhwan and Hahm, Younggyun and He, Zhong and Lee, Tony Kyungil and Santus, Enrico and Bond, Francis and Na, Seung-Hoon},
  year = 2022,
  month = oct,
  pages = {3226--3232},
  publisher = {International Committee on Computational Linguistics},
  address = {Gyeongju, Republic of Korea},
  urldate = {2026-05-14},
  langid = {english}
}

@misc{lakretzCausalTransformersPerform2021,
  title = {Causal {{Transformers Perform Below Chance}} on {{Recursive Nested Constructions}}, {{Unlike Humans}}},
  author = {Lakretz, Yair and Desbordes, Th{\'e}o and Hupkes, Dieuwke and Dehaene, Stanislas},
  year = 2021,
  publisher = {arXiv},
  doi = {10.48550/ARXIV.2110.07240},
  urldate = {2026-11-24},
  copyright = {Creative Commons Attribution 4.0 International},
  langid = {english}
}

@misc{lakretzExploringProcessingNested2020,
  title = {Exploring {{Processing}} of {{Nested Dependencies}} in {{Neural-Network Language Models}} and {{Humans}}},
  author = {Lakretz, Yair and Hupkes, Dieuwke and Vergallito, Alessandra and Marelli, Marco and Baroni, Marco and Dehaene, Stanislas},
  year = 2020,
  month = jun,
  number = {arXiv:2006.11098},
  eprint = {2006.11098},
  primaryclass = {cs.CL},
  publisher = {arXiv},
  doi = {10.48550/arXiv.2006.11098},
  urldate = {2026-11-25},
  archiveprefix = {arXiv},
  langid = {english}
}

@article{lakretzMechanismsHandlingNested2021,
  title = {Mechanisms for {{Handling Nested Dependencies}} in {{Neural-Network Language Models}} and {{Humans}}},
  author = {Lakretz, Yair and Hupkes, Dieuwke and Vergallito, Alessandra and Marelli, Marco and Baroni, Marco and Dehaene, Stanislas},
  year = 2021,
  month = aug,
  journal = {Cognition},
  volume = {213},
  pages = {104699},
  issn = {00100277},
  doi = {10.1016/j.cognition.2021.104699},
  urldate = {2026-05-14},
  langid = {english}
}

@article{lampinenCanLanguageModels2024a,
  title = {Can {{Language Models Handle Recursively Nested Grammatical Structures}}? {{A Case Study}} on {{Comparing Models}} and {{Humans}}},
  shorttitle = {Can {{Language Models Handle Recursively Nested Grammatical Structures}}?},
  author = {Lampinen, Andrew},
  year = 2024,
  month = dec,
  journal = {Computational Linguistics},
  volume = {50},
  number = {4},
  pages = {1441--1476},
  publisher = {MIT Press},
  address = {Cambridge, MA},
  issn = {0891-2017, 1530-9312},
  doi = {10.1162/coli_a_00525},
  urldate = {2026-06-04},
  langid = {english}
}

@inproceedings{lasriDoesBERTReally2022,
  title = {Does {{BERT Really Agree}} ? {{Fine-Grained Analysis}} of {{Lexical Dependence}} on a {{Syntactic Task}}},
  shorttitle = {Does {{BERT Really Agree}} ?},
  booktitle = {Findings of the {{Association}} for {{Computational Linguistics}}: {{ACL}} 2022},
  author = {Lasri, Karim and Lenci, Alessandro and Poibeau, Thierry},
  editor = {Muresan, Smaranda and Nakov, Preslav and Villavicencio, Aline},
  year = 2022,
  month = may,
  pages = {2309--2315},
  publisher = {Association for Computational Linguistics},
  address = {Dublin, Ireland},
  doi = {10.18653/v1/2022.findings-acl.181},
  urldate = {2026-07-12},
  langid = {english}
}

@inproceedings{lasriSubjectVerbAgreement2022a,
  title = {Subject {{Verb Agreement Error Patterns}} in {{Meaningless Sentences}}: {{Humans}} vs. {{BERT}}},
  shorttitle = {Subject {{Verb Agreement Error Patterns}} in {{Meaningless Sentences}}},
  booktitle = {Proceedings of the 29th {{International Conference}} on {{Computational Linguistics}}},
  author = {Lasri, Karim and Seminck, Olga and Lenci, Alessandro and Poibeau, Thierry},
  editor = {Calzolari, Nicoletta and Huang, Chu-Ren and Kim, Hansaem and Pustejovsky, James and Wanner, Leo and Choi, Key-Sun and Ryu, Pum-Mo and Chen, Hsin-Hsi and Donatelli, Lucia and Ji, Heng and Kurohashi, Sadao and Paggio, Patrizia and Xue, Nianwen and Kim, Seokhwan and Hahm, Younggyun and He, Zhong and Lee, Tony Kyungil and Santus, Enrico and Bond, Francis and Na, Seung-Hoon},
  year = 2022,
  month = oct,
  pages = {37--43},
  publisher = {International Committee on Computational Linguistics},
  address = {Gyeongju, Republic of Korea},
  urldate = {2026-07-12},
  langid = {english}
}

@article{linzenAssessingAbilityLSTMs2016,
  title = {Assessing the {{Ability}} of {{LSTMs}} to {{Learn Syntax-Sensitive Dependencies}}},
  author = {Linzen, Tal and Dupoux, Emmanuel and Goldberg, Yoav},
  year = 2016,
  month = dec,
  journal = {Transactions of the Association for Computational Linguistics},
  volume = {4},
  pages = {521--535},
  issn = {2307-387X},
  doi = {10.1162/tacl_a_00115},
  urldate = {2026-05-18},
  langid = {english}
}

@inproceedings{luEncodedNotDecoded2026,
  title = {Encoded but {{Not Decoded}}: {{Layer-Localized Evidence}} for a {{Three-Level Gap}} in {{LLM Syntax}}},
  shorttitle = {Encoded but {{Not Decoded}}},
  booktitle = {Proceedings of the 15th {{International Joint Conference}} on {{Natural Language Processing}} and the 5th {{Conference}} of the {{Asia-Pacific Chapter}} of the {{Association}} for {{Computational Linguistics}} ({{Volume}} 1: {{Long Papers}})},
  author = {Lu, Zhen Yan and Wang, He and Huang, Xiao Hui},
  year = 2026,
  pages = {3063--3080},
  publisher = {Association for Computational Linguistics},
  address = {Hengqin, China},
  doi = {10.18653/2026.aacl-long.140},
  urldate = {2026-11-20},
  langid = {english}
}

@inproceedings{madhusudanDogCatChased2026,
  title = {The {{Dog}} the {{Cat Chased Stumped}} the {{Model}}: {{Measuring When Language Models Abandon Structure}} for {{Shortcuts}}},
  shorttitle = {The {{Dog}} the {{Cat Chased Stumped}} the {{Model}}},
  booktitle = {Proceedings of the 19th {{Conference}} of the {{European Chapter}} of the {{Association}} for {{Computational Linguistics}} ({{Volume}} 1: {{Long Papers}})},
  author = {Madhusudan, Sangmitra and Chen, Kai Ge and Emami, A Li},
  year = 2026,
  pages = {428--453},
  publisher = {Association for Computational Linguistics},
  address = {Rabat, Morocco},
  doi = {10.18653/v1/2026.eacl-long.19},
  urldate = {2026-11-20},
  langid = {english}
}

@article{manningEmergentLinguisticStructure2020,
  title = {Emergent {{Linguistic Structure}} in {{Artificial Neural Networks Trained}} by {{Self-Supervision}}},
  author = {Manning, Christopher D. and Clark, Kevin and Hewitt, John and Khandelwal, Urvashi and Levy, Omer},
  year = 2020,
  month = dec,
  journal = {Proceedings of the National Academy of Sciences},
  volume = {117},
  number = {48},
  pages = {30046--30054},
  issn = {0027-8424, 1091-6490},
  doi = {10.1073/pnas.1907367117},
  urldate = {2026-11-20},
  langid = {english}
}

@inproceedings{marvinTargetedSyntacticEvaluation2018,
  title = {Targeted {{Syntactic Evaluation}} of {{Language Models}}},
  booktitle = {Proceedings of the 2018 {{Conference}} on {{Empirical Methods}} in {{Natural Language Processing}}},
  author = {Marvin, Rebecca and Linzen, Tal},
  year = 2018,
  pages = {1192--1202},
  publisher = {Association for Computational Linguistics},
  address = {Brussels, Belgium},
  doi = {10.18653/v1/D18-1151},
  urldate = {2026-01-31},
  langid = {english}
}

@misc{nandaProgressMeasuresGrokking2023,
  title = {Progress {{Measures}} for {{Grokking Via Mechanistic Interpretability}}},
  author = {Nanda, Neel and Chan, Lawrence and Lieberum, Tom and Smith, Jess and Steinhardt, Jacob},
  year = 2023,
  month = oct,
  number = {arXiv:2301.05217},
  eprint = {2301.05217},
  publisher = {arXiv},
  doi = {10.48550/arXiv.2301.05217},
  urldate = {2026-11-24},
  archiveprefix = {arXiv},
  langid = {english}
}

@inproceedings{newmanRefiningTargetedSyntactic2021,
  title = {Refining {{Targeted Syntactic Evaluation}} of {{Language Models}}},
  booktitle = {Proceedings of the 2021 {{Conference}} of the {{North American Chapter}} of the {{Association}} for {{Computational Linguistics}}: {{Human Language Technologies}}},
  author = {Newman, Benjamin and Ang, Kai-Siang and Gong, Ju Lia and Hewitt, John},
  year = 2021,
  pages = {3710--3723},
  publisher = {Association for Computational Linguistics},
  address = {Online},
  doi = {10.18653/v1/2021.naacl-main.290},
  urldate = {2026-05-14},
  langid = {english}
}

@misc{qwenQwen25TechnicalReport2025a,
  title = {Qwen2.5 {{Technical Report}}},
  author = {Qwen and Yang, An and Yang, Bao Song and Zhang, Bei Chen and Hui, Bin Yuan and Zheng, Bo and Yu, Bo Wen and Li, Cheng Yuan and Liu, Da Yi Heng and Huang, Fei and Wei, Hao Ran and Lin, Huan and Yang, Jian and Tu, Jian Hong and Zhang, Jian Wei and Yang, Jian Xin and Yang, Jia Xi and Zhou, Jing Ren and Lin, Jun Yang and Dang, Kai and Lu, Ke Ming and Bao, Ke Qin and Yang, Ke Xin and Yu, Le and Li, Mei and Xue, Ming Feng and Zhang, Pei and Zhu, Qin and Men, Rui and Lin, Run Ji and Li, Tian Hao and Tang, Tian Yi and Xia, Ting Yu and Ren, Xing Zhang and Ren, Xuan Cheng and Fan, Yang and Su, Yang and Zhang, Yi Chang and Wan, Yu and Liu, Yu Qiong and Cui, Ze Yu and Zhang, Zhen Ru and Qiu, Zi Han},
  year = 2024,
  number = {arXiv:2412.15115},
  eprint = {2412.15115},
  publisher = {arXiv},
  doi = {10.48550/ARXIV.2412.15115},
  urldate = {2026-11-24},
  archiveprefix = {arXiv},
  copyright = {arXiv.org perpetual, non-exclusive license},
  langid = {english}
}

@techreport{Radford2019LanguageMA,
  title = {Language Models Are Unsupervised Multitask Learners},
  author = {Radford, Alec and Wu, Jeffrey and Child, Rewon and Luan, David and Amodei, Dario and Sutskever, Ilya},
  year = 2019,
  institution = {OpenAI},
  langid = {english}
}

@article{srivastavaImitationGameQuantifying2023a,
  title = {Beyond the {{Imitation Game}}: {{Quantifying}} and {{Extrapolating}} the {{Capabilities}} of {{Language Models}}},
  shorttitle = {Beyond the {{Imitation Game}}},
  author = {Srivastava, Aarohi and Rastogi, Abhinav and Rao, Abhishek and Shoeb, Abu Awal Md and Abid, Abubakar and Fisch, Adam and Brown, Adam R. and Santoro, Adam and Gupta, Aditya and {Garriga-Alonso}, Adri{\`a} and Kluska, Agnieszka and Lewkowycz, Aitor and Agarwal, Akshat and Power, Alethea and Ray, Alex and Warstadt, Alex and Kocurek, Alexander W. and Safaya, A Li and Tazarv, Ali and Xiang, A Li Ce and Parrish, Alicia and Nie, Allen and Hussain, Aman and Askell, Amanda and Dsouza, Amanda and Slone, Ambrose and Rahane, Ameet and Iyer, Anantharaman S. and Andreassen, Anders and Madotto, Andrea and Santilli, Andrea and Stuhlm{\"u}ller, Andreas and Dai, Andrew M. and La, Andrew and Lampinen, Andrew K. and Zou, Andy and Jiang, An Ge La and Chen, An Ge Li Ca and Vuong, Anh and Gupta, Animesh and Gottardi, Anna and Norelli, Antonio and Venkatesh, Anu and Gholamidavoodi, Arash and Tabassum, Arfa and Menezes, Arul and Kirubarajan, Arun and Mullokandov, Asher and Sabharwal, Ashish and Herrick, Austin and Efrat, Avia and Erdem, Aykut and Karakas, Ayla and Roberts, B. Ryan and Loe, Bao Sheng and Zoph, Barret and Bojanowski, Bartlomiej and {\"O}zyurt, Batuhan and Hedayatnia, Behnam and Neyshabur, Behnam and Inden, Benjamin and Stein, Benno and Ekmekci, Berk and Lin, Bill Yuchen and Howald, Blake and Orinion, Bryan and Diao, Cameron and Dour, Cameron and Stinson, Catherine and Argueta, Cedrick and Ram{\'i}rez, C{\`e}sar Ferri and Singh, Chandan and Rathkopf, Charles and Meng, Chen Lin and Baral, Chitta and Wu, Chi Yu and {Callison-Burch}, Chris and Waites, Chris and Voigt, Christian and Manning, Christopher D. and Potts, Christopher and Ramirez, Cindy and Rivera, Clara E. and Siro, Clemencia and Raffel, Colin and Ashcraft, Courtney and Garbacea, Cristina and Sileo, Da Mi En and Garrette, Dan and Hendrycks, Dan and Kilman, Dan and Roth, Dan and Freeman, Daniel and Khashabi, Daniel and Levy, Daniel and Gonz{\'a}lez, Daniel Mosegu{\'i} and Perszyk, Danielle and Hernandez, Danny and Chen, Dan Qi and Ippolito, Daphne and Gilboa, Dar and Dohan, David and Drakard, David and Jurgens, David and Datta, Debajyoti and Ganguli, Deep and Emelin, Denis and Kleyko, Denis and Yuret, Deniz and Chen, Derek and Tam, Derek and Hupkes, Dieuwke and Misra, Diganta and Buzan, Dilyar and Mollo, Dimitri Coelho and Yang, Di Yi and Lee, Dong-Ho and Schrader, Dylan and Shutova, Ekaterina and Cubuk, Ekin Dogus and Segal, Elad and Hagerman, Eleanor and Barnes, Elizabeth and Donoway, Elizabeth and Pavlick, Ellie and Rodol{\`a}, Emanuele and Lam, Emma and Chu, Eric and Tang, Eric and Erdem, Erkut and Chang, Ernie and Chi, Ethan A. and Dyer, Ethan and Jerzak, Ethan J. and Kim, Ethan and Manyasi, Eunice Engefu and Zheltonozhskii, Evgenii and Xia, Fan Yue and Siar, Fatemeh and {Mart{\'i}nez-Plumed}, Fernando and Happ{\'e}, Francesca and Chollet, Fran{\c c}ois and Rong, Frieda and Mishra, Gaurav and Winata, Genta Indra and de Melo, Gerard and Kruszewski, Germ{\'a}n and Parascandolo, Giambattista and Mariani, Giorgio and Wang, Gloria and {Jaimovitch-L{\'o}pez}, Gonzalo and Betz, Gregor and {Gur-Ari}, Guy and Galijasevic, Hana and Kim, Hannah and Rashkin, Hannah and Hajishirzi, Hannaneh and Mehta, Harsh and Bogar, Hayden and Shevlin, Henry and Sch{\"u}tze, Hinrich and Yakura, Hiromu and Zhang, Hong Ming and Wong, Hugh Mee and Ng, Ian and Noble, Isaac and Jumelet, Jaap and Geissinger, Jack and Kernion, Jackson and Hilton, Jacob and Lee, Jaehoon and Fisac, Jaime Fern{\'a}ndez and Simon, James B. and Koppel, James and Zheng, James and Zou, James and Kocon, Jan and Thompson, Jana and Wingfield, Janelle and Kaplan, Jared and Radom, Jarema and {Sohl-Dickstein}, Jascha and Phang, Jason and Wei, Jason and Yosinski, Jason and Novikova, Jekaterina and Bosscher, Jelle and Marsh, Jennifer and Kim, Jeremy and Taal, Jeroen and Engel, Jesse H. and Alabi, Jesujoba and Xu, Jia Cheng and Song, Jia Ming and Tang, Jillian and Waweru, Joan and Burden, John and Miller, John and Balis, John U. and Batchelder, Jonathan and Berant, Jonathan and Frohberg, J{\"o}rg and Rozen, Jos and {Hern{\'a}ndez-Orallo}, Jos{\'e} and Boudeman, Joseph and Guerr, Joseph and Jones, Joseph and Tenenbaum, Joshua B. and Rule, Joshua S. and Chua, Joyce and Kanclerz, Kamil and Livescu, Karen and Krauth, Karl and Gopalakrishnan, Karthik and Ignatyeva, Katerina and Markert, Katja and Dhole, Kaustubh D. and Gimpel, Kevin and Omondi, Kevin and Mathewson, Kory W. and Chiafullo, Kristen and Shkaruta, Ksenia and Shridhar, Kumar and McDonell, Kyle and Richardson, Kyle and Reynolds, Laria and Gao, Le O and Zhang, Li and Dugan, Liam and Qin, Lian Hui and Ochando, Lidia Contreras and Morency, Louis-Philippe and Moschella, Luca and Lam, Lucas and Noble, Lucy and Schmidt, Ludwig and He, Lu Heng and Col{\'o}n, Luis Oliveros and Metz, Luke and Senel, L{\"u}tfi Kerem and Bosma, Maarten and Sap, Maarten and ter Hoeve, Maartje and Farooqi, Maheen and Faruqui, Manaal and Mazeika, Mantas and Baturan, Marco and Marelli, Marco and Maru, Marco and {Ram{\'i}rez-Quintana}, Mar{\'i}a Jos{\'e} and Tolkiehn, Marie and Giulianelli, Mario and Lewis, Martha and Potthast, Martin and Leavitt, Matthew L. and Hagen, Matthias and Schubert, M{\'a}ty{\'a}s and Baitemirova, Medina and Arnaud, Melody and McElrath, Melvin and Yee, Michael A. and Cohen, Michael and Gu, Michael and Ivanitskiy, Michael I. and Starritt, Michael and Strube, Michael and Swedrowski, Michal and Bevilacqua, Michele and Yasunaga, Michihiro and Kale, Mihir and Cain, Mike and Xu, Mi Me E and Suzgun, Mirac and Walker, Mitch and Tiwari, Mo and Bansal, Mohit and Aminnaseri, Moin and Geva, Mor and Gheini, Mozhdeh and T, Mukund Varma and Peng, Nan Yun and Chi, Nathan A. and Lee, Nayeon and Krakover, Neta Gur-Ari and Cameron, Nicholas and Roberts, Nicholas and Doiron, Nick and Martinez, Nicole and Nangia, Nikita and Deckers, Niklas and Muennighoff, Niklas and Keskar, Nitish Shirish and Iyer, Niveditha and Constant, Noah and Fiedel, Noah and Wen, Nuan and Zhang, Oliver and Agha, Omar and Elbaghdadi, Omar and Levy, Omer and Evans, Owain and Casares, Pablo Antonio Moreno and Doshi, Parth and Fung, Pascale and Liang, Paul Pu and Vicol, Paul and Alipoormolabashi, Pegah and Liao, Pei Yuan and Liang, Percy and Chang, Peter and Eckersley, Peter and Htut, Phu Mon and Hwang, Pinyu and Milkowski, Piotr and Patil, Piyush and Pezeshkpour, Pouya and Oli, Priti and Mei, Qiao Zhu and Lyu, Qing and Chen, Qin Lang and Banjade, Rabin and Rudolph, Rachel Etta and Gabriel, Raefer and Habacker, Rahel and Risco, Ramon and Milli{\`e}re, Rapha{\"e}l and Garg, Rhythm and Barnes, Richard and Saurous, Rif A. and Arakawa, Riku and Raymaekers, Robbe and Frank, Robert and Sikand, Rohan and Novak, Roman and Sitelew, Roman and LeBras, Ronan and Liu, Rosanne and Jacobs, Rowan and Zhang, Rui and Salakhutdinov, Ruslan and Chi, Ryan and Lee, Ryan and Stovall, Ryan and Teehan, Ryan and Yang, Rylan and Singh, Sahib and Mohammad, Saif M. and Anand, Sajant and Dillavou, Sam and Shleifer, Sam and Wiseman, Sam and Gruetter, Samuel and Bowman, Samuel R. and Schoenholz, Samuel S. and Han, Sanghyun and Kwatra, Sanjeev and Rous, Sarah A. and Ghazarian, Sarik and Ghosh, Sayan and Casey, Sean and Bischoff, Sebastian and Gehrmann, Sebastian and Schuster, Sebastian and Sadeghi, Sepideh and Hamdan, Shadi and Zhou, Sharon and Srivastava, Shashank and Shi, Sherry and Singh, Shikhar and Asaadi, Shi Ma and Gu, Shixiang Shane and Pachchigar, Shubh and Toshniwal, Shubham and Upadhyay, Shyam and Debnath, Shyamolima (Shammie) and Shakeri, Siamak and Thormeyer, Simon and Melzi, Simone and Reddy, Siva and Makini, Sneha Priscilla and Lee, Soo-Hwan and Torene, Spencer and Hatwar, Sriharsha and Dehaene, Stanislas and Divic, Stefan and Ermon, Stefano and Biderman, Stella and Lin, Stephanie and Prasad, Stephen and Piantadosi, Steven T. and Shieber, Stuart M. and Misherghi, Summer and Kiritchenko, Svetlana and Mishra, Swaroop and Linzen, Tal and Schuster, Tal and Li, Tao and Yu, Tao and Ali, Tariq and Hashimoto, Tatsu and Wu, Te-Lin and Desbordes, Th{\'e}o and Rothschild, Theodore and Phan, Thomas and Wang, Tian Le and Nkinyili, Tiberius and Schick, Timo and Kornev, Timofei and Tunduny, Titus and Gerstenberg, Tobias and Chang, Trenton and Neeraj, Trishala and Khot, Tushar and Shultz, Tyler and Shaham, Uri and Misra, Vedant and Demberg, Vera and Nyamai, Victoria and Raunak, Vikas and Ramasesh, Vinay V. and Prabhu, Vinay Uday and Padmakumar, Vishakh and Srikumar, Vivek and Fedus, William and Saunders, William and Zhang, William and Vossen, Wout and Ren, Xiang and Tong, Xiao Yu and Zhao, Xin Ran and Wu, Xin Yi and Shen, Xu Dong and Yaghoobzadeh, Yadollah and Lakretz, Yair and Song, Yang Qiu and Bahri, Yasaman and Choi, Yejin and Yang, Yi Chi and Hao, Yi Ding and Chen, Yi Fu and Belinkov, Yonatan and Hou, Yu and Hou, Yu Fang and Bai, Yun Tao and Seid, Zachary and Zhao, Zhuo Ye and Wang, Zi Jian and Wang, Zijie J. and Wang, Zi Rui and Wu, Zi Yi},
  year = 2023,
  journal = {Trans. Mach. Learn. Res.},
  volume = {2023},
  urldate = {2026-11-20},
  langid = {english}
}

@article{wagersAgreementAttractionComprehension2009,
  title = {Agreement {{Attraction}} in {{Comprehension}}: {{Representations}} and {{Processes}}},
  shorttitle = {Agreement {{Attraction}} in {{Comprehension}}},
  author = {Wagers, Matthew W. and Lau, Ellen F. and Phillips, Colin},
  year = 2009,
  month = aug,
  journal = {Journal of Memory and Language},
  volume = {61},
  number = {2},
  pages = {206--237},
  issn = {0749-596X},
  doi = {10.1016/j.jml.2009.04.002},
  urldate = {2026-11-24},
  langid = {english}
}

@article{wilsonSubjectverbAgreementSeq2Seq2023a,
  title = {Subject-{{Verb Agreement}} with {{Seq2Seq Transformers}}: {{Bigger Is Better}}, but {{Still Not Best}}},
  shorttitle = {Subject-{{Verb Agreement}} with {{Seq2Seq Transformers}}},
  author = {Wilson, Michael and Zhou, Zhenghao and Frank, Robert},
  year = 2023,
  journal = {Society for Computation in Linguistics},
  volume = {6},
  number = {1},
  pages = {1--11},
  publisher = {University of Massachusetts Amherst},
  issn = {2834-1007},
  doi = {10.7275/D5GB-V650},
  urldate = {2026-05-18},
  langid = {english}
}

@inproceedings{zacharopoulosAssessingInfluenceAttractorverb2023,
  title = {Assessing the {{Influence}} of {{Attractor-Verb Distance}} on {{Grammatical Agreement}} in {{Humans}} and {{Language Models}}},
  booktitle = {Proceedings of the 2023 {{Conference}} on {{Empirical Methods}} in {{Natural Language Processing}}},
  author = {Zacharopoulos, Christos and Desbordes, Th{\'e}o and {Sabl{\'e}-Meyer}, Mathias},
  year = 2023,
  pages = {16081--16090},
  publisher = {Association for Computational Linguistics},
  address = {Singapore},
  doi = {10.18653/v1/2023.emnlp-main.998},
  urldate = {2026-05-24},
  langid = {english}
}

@inproceedings{zhongClockPizzaTwo2023,
  title = {The {{Clock}} and the {{Pizza}}: {{Two Stories}} in {{Mechanistic Explanation}} of {{Neural Networks}}},
  shorttitle = {The {{Clock}} and the {{Pizza}}},
  booktitle = {Advances in {{Neural Information Processing Systems}} 36},
  author = {Zhong, Zi Qian and Liu, Zi Ming and Tegmark, Max and Andreas, Jacob},
  year = 2023,
  pages = {27223--27250},
  publisher = {Neural Information Processing Systems Foundation, Inc. (NeurIPS)},
  address = {New Orleans, Louisiana, USA},
  doi = {10.52202/075280-1186},
  urldate = {2026-06-20},
  isbn = {978-1-7138-9911-2},
  langid = {english}
}
